\documentclass[letterpaper]{article} 
\usepackage[preprint]{aaai2027}  
\usepackage[hyphens]{url}  
\usepackage{graphicx} 
\usepackage{natbib}  
\usepackage{caption} 
\usepackage{amsmath}
\usepackage{amsfonts}
\usepackage{mathabx}
\usepackage{amsthm}

\newtheorem{theorem}{Theorem}

\usepackage{algorithm}
\usepackage{algorithmic}

\usepackage{newfloat}
\usepackage{listings}
\DeclareCaptionStyle{ruled}{labelfont=normalfont,labelsep=colon,strut=off} 
\floatstyle{ruled}
\newfloat{listing}{tb}{lst}{}
\floatname{listing}{Listing}

\usepackage{booktabs}
\usepackage{multirow}
\usepackage{array}

\title{Policy-Guided Latent Subgoal Learning for Hierarchical Offline Multi-Agent Goal-Conditioned Reinforcement Learning}
\author{
    Shiyi Yang\textsuperscript{\rm 1},
    Rongpeng Li\textsuperscript{\rm 1}\thanks{Corresponding author.},
    Niannian Wu\textsuperscript{\rm 1},
    Kechen Meng\textsuperscript{\rm 1},
    Zhifeng Zhao\textsuperscript{\rm 1,2}
}

\affiliations{
    \textsuperscript{\rm 1}College of Information Science
    and Electronic Engineering, Zhejiang University,
    Hangzhou, China\\
    \textsuperscript{\rm 2}Zhejiang Lab, Hangzhou, China\\
    \{12531136, lirongpeng, 12331120, mengkechen\}@zju.edu.cn,
    zhaozf@zhejianglab.org
}

\begin{document}

\maketitle

\begin{abstract}

Hierarchical goal-conditioned reinforcement learning (GCRL)
methods such as HIQL address long horizons through high-level
subgoal selection and low-level action execution.
Nevertheless, HIQL-CTDE, a hierarchical extension to
offline cooperative multi-agent learning under centralized
training with decentralized execution (CTDE), encounters
a representation supervision gap: centralized value learning
does not supervise the separate local subgoal encoders,
whose outputs are detached during hierarchical policy
optimization. We propose Policy-Guided Latent Subgoal Learning
(PGLS) to connect these components. PGLS combines centralized
goal-conditioned advantage-weighted regression with bottom-up
low-level policy guidance. During training, a reference policy
learned from uncompressed local observation pairs guides the
latent-subgoal-conditioned policy to retain action-relevant
behavior; execution remains fully decentralized.
Experiments across all $45$ configurations of the AntMaze and AntSoccer suites in MangoBench show that PGLS
substantially improves upon HIQL-CTDE and compares favorably
with representative offline multi-agent GCRL baselines.
\end{abstract}

\begin{links}
    \link{Code}{https://github.com/zjunice/AAAI2027_PGLS}
\end{links}
\section{Introduction}

Offline reinforcement learning (RL) learns policies from
pre-collected data without further interaction with the
environment. Goal-conditioned reinforcement learning (GCRL)
extends this setting to a family of goals.
Nevertheless, due to the inherent reward sparsity in GCRL,
long state--goal distances make
value estimation and policy learning difficult
\cite{park2025ogbench}. 
Hierarchical Implicit Q-Learning (HIQL) addresses this
challenge by decomposing long-horizon
control into high-level subgoal selection and low-level action
execution \cite{park2023hiql}. Owing to its strong empirical performance, HIQL has served
as a common backbone for subsequent advances in offline GCRL \cite{ahn2025option,hyeon2026action,giammarino2025physics}.
Extending this successful framework to cooperative multi-agent
settings under centralized training with decentralized
execution (CTDE) is therefore a natural next step. MangoBench follows this
direction by introducing Independent HIQL (IHIQL) under
decentralized training and decentralized execution, and
HIQL-CTDE under centralized training with decentralized
execution \cite{wang2026mangobench}. The reported results,
however, exhibit a counterintuitive pattern: IHIQL performs
strongly across many settings, whereas HIQL-CTDE does not consistently improve over IHIQL
and performs worse in several settings, despite having access
to joint information during training \cite{wang2026mangobench}.

This observation is surprising because centralized training is
expected to improve the evaluation of coordinated team
behavior. We identify a representation supervision gap in HIQL-CTDE, arising from how
centralized evaluation is connected to the local latent
subgoals used for decentralized execution. In single-agent
HIQL, the representation used to construct hindsight latent
subgoals also participates in goal-conditioned value learning,
providing a value--representation pathway that can shape the
latent space. HIQL-CTDE instead evaluates team-level progress
through a global representation of joint observations and
goals, while each decentralized policy constructs latent
subgoals using a separate local encoder
\cite{wang2026mangobench}. The resulting team advantage
determines how strongly offline joint transitions are weighted
during policy extraction, but does not directly specify which
local information should be preserved in each agent's latent
space. Moreover, because the local latent subgoal is treated as
fixed in the low-level policy-learning objective, action
supervision does not directly shape the representation used for
decentralized execution.

One established approach to connecting centralized evaluation
with agent-wise policy learning is value decomposition, which
factorizes a team value into agent-wise utilities \cite{sunehag2018value,rashid2020monotonic}. In HIQL-CTDE, hierarchical policies are extracted from temporal differences of action-free goal-conditioned values, while local latent subgoals serve as intermediate representations for action generation.
Consequently, the centralized signal weights hindsight
transitions without directly supervising the separate
local subgoal encoders. Under this architecture, value decomposition alone does
not resolve this representation-learning problem without
an explicit supervision pathway to the local encoder.

We address this problem by proposing PGLS. PGLS retains the centralized
value-learning backbone and decentralized hierarchical
policies of HIQL-CTDE, while using low-level policy
supervision to train the local encoder. A direct solution, termed PGLS-Direct, restores the gradient pathway from the dataset-action objective to the local encoder. However, individual dataset actions may contain variation that is not predictable from the local hindsight context. PGLS instead introduces a training-only reference policy to learn conditional behavior from uncompressed local observation pairs and their corresponding dataset actions under the same team-aware weighting. A centralized advantage-weighted matching objective
then transfers this supervision to the
latent-subgoal-conditioned low-level policy and local encoder,
encouraging the latent subgoals to retain information required
for local action prediction. For potentially multimodal
action distributions, the same principle is instantiated with
conditional flow policies through vector-field matching
\cite{dong2026efficient}. The centralized value learner and
reference policy are used only during training, while
execution remains fully decentralized.

The main contributions are summarized as follows:

\begin{itemize}
    \item A structural analysis identifies a representation supervision gap in
    HIQL-CTDE between centralized team evaluation and the
    agent-wise latent subgoals used for decentralized
    action generation.

    \item PGLS complements the conventional top-down execution
	hierarchy with bottom-up guidance from low-level
action prediction to latent subgoal learning. Centralized
advantages prioritize joint transitions, while a training-only
reference policy guides each local latent
subgoal to retain information needed for local action
prediction, thereby mitigating action-relevant information loss during latent encoding.

    \item An optimization analysis shows that ideal Gaussian
    reference guidance preserves the expected scale-normalized team-weighted
    local-encoder gradient while filtering a
zero-mean weighted action-residual gradient component
from single-transition supervision. Experiments
    across $45$ MangoBench settings, together with a
    conditional-flow extension, evaluate these benefits across
    task difficulties and policy classes.
\end{itemize}

\section{Related Work}

\paragraph{Offline and Hierarchical GCRL.}
Offline GCRL learns goal-reaching policies from pre-collected
datasets without further environment interaction. Hindsight
relabeling expands state-goal training pairs and provides an
effective signal under sparse rewards
\cite{schaul2015universal,andrychowicz2017hindsight}.
Subsequent methods improve offline GCRL through conservative
value learning, implicit policy extraction, and representation
learning
\cite{kumar2020conservative,kostrikov2022offline,
eysenbach2022contrastive,myers2025offline}.
However, long-horizon goal reaching remains challenging as
errors in value estimation and policy extraction accumulate
over extended horizons
\cite{park2025ogbench}.

Hierarchical GCRL addresses this challenge through temporal
abstraction by separating high-level subgoal selection from
low-level execution
\cite{sutton1999between,nachum2018data,levy2019learning}.
Existing approaches explore graph-based planning
\cite{kim2023imitating}, learned subgoal representations
\cite{chane2021goal,kim2021landmark,
wang2024probabilistic,li2025highly}, and value-guided
hierarchical policy extraction
\cite{park2023hiql,ahn2025option}.
These methods mainly focus on improving planning, value
estimation, or policy extraction. Recent studies further
investigate representation sufficiency for control and
expressive conditional policy modeling
\cite{hyeon2026action,dong2026efficient}.
Nevertheless, how to learn latent subgoals that preserve
execution-relevant information under decentralized control
remains largely unexplored.

\paragraph{Offline and Goal-Conditioned Multi-Agent RL.}
Recent benchmarks have extended offline GCRL to cooperative
multi-agent settings and introduced several representative
baselines \cite{wang2026mangobench}. GCMBC learns decentralized
goal-conditioned policies through behavior cloning, while ICRL
applies contrastive goal-conditioned representation learning
independently to each agent
\cite{ghosh2021learning,eysenbach2022contrastive}. IHIQL
introduces hierarchical subgoal selection and action execution
but retains independent learning across agents. GCOMIGA and
GCOMAR instead incorporate centralized training through
global-to-local value regularization and actor rectification,
respectively \cite{wang2023offline,pan2022plan}. These methods
address direct policy learning, temporal abstraction, or
centralized coordination, but do not explicitly study how
team-level evaluation can shape the local latent subgoals used
for decentralized execution. PGLS connects these components by
combining hierarchical temporal abstraction and centralized
team evaluation with policy-guided learning of locally
executable subgoals.

Related studies also introduce goals or subgoals into
cooperative multi-agent RL for coordination and learning. Latent Goal
Allocation infers assignments between agents and explicitly
specified subgoals from demonstrations \cite{chen2021latent}.
MASER selects agent-specific subgoals using individual and team
action values and constructs intrinsic rewards for exploration
\cite{jeon2022maser}, while LAGMA uses latent goal-reaching
trajectories to guide value learning \cite{na2024lagma}. In
contrast, PGLS treats the latent subgoal as the execution
interface of the hierarchical policy and learns its
representation through policy-guided behavioral alignment. It
therefore connects team-level evaluation to decentralized
action generation without explicit goal assignment, auxiliary
rewards, or reward shaping.
\begin{figure*}[t]
    \centering
    \includegraphics[width=\linewidth]{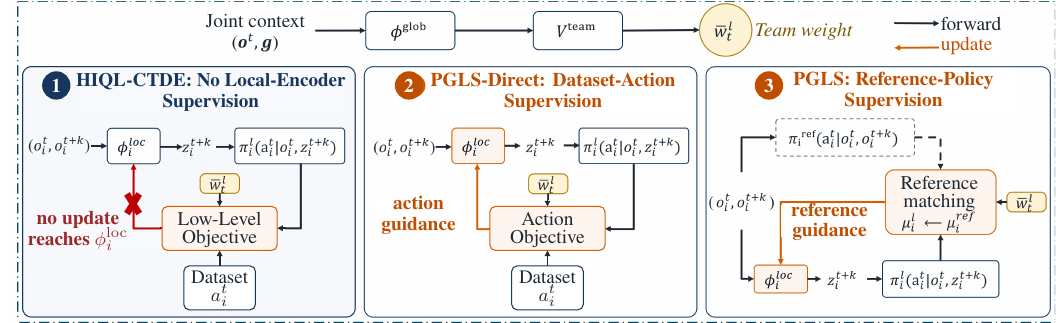}
    \caption{Overview of PGLS. Centralized evaluation provides
team-aware weights. The three panels differ in local-encoder
supervision: (1) none in HIQL-CTDE, (2) dataset-action
supervision in PGLS-Direct, and (3) conditional behavior
transfer from a raw-context reference policy in PGLS.
Black and orange arrows denote forward computation and
parameter updates, respectively; the centralized evaluator
and reference policy are used only during training.}
    \label{fig:framework}
\end{figure*}
\section{Preliminaries}

\subsection{Problem Setting}

Offline GCRL with $N$ agents is
modeled as a decentralized partially observable Markov decision
process (Dec-POMDP)
$\mathcal M=\langle
\mathcal S,
\{\mathcal O_i\}_{i=1}^N,
\{\mathcal A_i\}_{i=1}^N,
P,\mathcal G,r,\gamma
\rangle$.
At time step $t$, the environment is in a global state
$s^t\in\mathcal S$. Each agent $i$ receives a local observation
$o_i^t\in\mathcal O_i$ and selects an action
$a_i^t\in\mathcal A_i$.
The joint observation and action are denoted by
$\mathbf o^t=(o_1^t,\ldots,o_N^t)$ and
$\mathbf a^t=(a_1^t,\ldots,a_N^t)$, respectively, and the
environment evolves according to
$P(s^{t+1}\mid s^t,\mathbf a^t)$.
Each episode is conditioned on a joint goal
$\mathbf g=(g_1,\ldots,g_N)\in\mathcal G$, where $g_i$ is the
projection of the shared team goal onto the local observation
coordinates of agent $i$, rather than an independent per-agent
task. In the joint-control environments considered here, all
agents receive the same sparse goal-reaching reward:
$r_t=0$ when the joint configuration reaches the relabeled
goal and $r_t=-1$ otherwise. 

The learner receives a fixed offline dataset
$\mathcal D=\{\tau^m\}_{m=1}^M$, with the $m$-th trajectory 
$\tau^m=(\mathbf o_0^m,\mathbf a_0^m,\mathbf o_1^m,\ldots,
\mathbf o_T^m)$.
Training goals, rewards, and bootstrap masks follow the
hindsight relabeling protocol of MangoBench
\cite{wang2026mangobench}.
The objective is to maximize
\[
J(\pi;\mathbf g)
=
\mathbb E_{\tau\sim p_\pi(\cdot\mid\mathbf g)}
\left[
\sum\nolimits_{t=0}^{\infty}\gamma^t r_t
\right]
\]
using only data-supported supervision.
Under CTDE, joint observations, joint goals, and centralized value
estimates are available during training, whereas agent $i$
acts only on $(o_i^t,g_i)$ at execution. The deployed policy
therefore satisfies
\begin{equation}
\pi(\mathbf a^t\mid\mathbf o^t,\mathbf g)
=
\prod\nolimits_{i=1}^{N}
\pi_i(a_i^t\mid o_i^t,g_i).
\label{eq:policy-factorization}
\end{equation}

\subsection{HIQL-CTDE}
\label{sec:hiql_ctde}

HIQL-CTDE extends hierarchical offline goal-conditioned
learning to cooperative multi-agent control under centralized
training and decentralized execution. During training, joint
information is used to evaluate team-level goal progress,
whereas each agent must ultimately execute from its local
information. Accordingly, the centralized value learner and
the decentralized hierarchy operate on different
representations.

\paragraph{Centralized Evaluation.}
Each agent estimates a centralized team value
$V^{\mathrm{team}}(o^t,g)$ from joint observations
and goals, omitting the agent index for brevity:
\begin{equation}
h_t^{\mathrm{glob}}
=
\phi^{\mathrm{glob}}(\mathbf{o}^t,\mathbf{g}),
\quad
V^{\mathrm{team}}(\mathbf{o}^t,\mathbf{g})
=
v^{\mathrm{team}}(h_t^{\mathrm{glob}}),
\label{eq:global-team-value}
\end{equation}
where $\phi^{\mathrm{glob}}$ denotes the global encoder,
and $h_t^{\mathrm{glob}}$ is the resulting global representation,
while $v^{\mathrm{team}}$ indicates the value prediction function.
The global encoder is learned through the centralized value
objective, enabling team-level progress to be evaluated from
joint information.

A defining property of HIQL-CTDE is that this evaluator is
action-free: $V^{\mathrm{team}}$ evaluates
observation--goal pairs rather than joint actions. We measure team
progress using $k$-step and $1$-step value differences, with
$t+k$ clipped separately at each level
\begin{equation}
\begin{aligned}
A_t^h
&=
V^{\mathrm{team}}(\mathbf{o}^{t+k},\mathbf{g})
-
V^{\mathrm{team}}(\mathbf{o}^{t},\mathbf{g}),
\\
A_t^\ell
&=
V^{\mathrm{team}}(\mathbf{o}^{t+1},\mathbf{o}^{t+k})
-
V^{\mathrm{team}}(\mathbf{o}^{t},\mathbf{o}^{t+k}),
\end{aligned}
\label{eq:hiql-team-advantages}
\end{equation}
which are converted into scalar regression weights
\begin{equation}
w_t^h=\min\{e^{\beta_h A_t^h},w_{\max}\},
\, 
w_t^\ell=\min\{e^{\beta_\ell A_t^\ell},w_{\max}\}.
\label{eq:hiql-team-weights}
\end{equation}
Thus, centralized evaluation affects hierarchical policy
learning by changing the relative importance assigned to
individual hindsight samples.

\paragraph{Local Hierarchical Control.}
The hierarchy used for decentralized control relies on a
different representation constructed from agent-local
information. For agent $i$, a future local observation is
encoded as
\begin{equation}
z_i^{t+k}
=
\phi_i^{\mathrm{loc}}
(o_i^t,o_i^{t+k}).
\label{eq:local-hindsight-latent}
\end{equation}
During training, $z_i^{t+k}$ provides the hindsight subgoal
used by the high- and low-level policies. During decentralized
execution, the unavailable future observation is replaced by
a subgoal predicted from local information,
$\hat z_i^t\sim\pi_i^h(\cdot\mid o_i^t,g_i)$, followed by
$a_i^t\sim\pi_i^\ell(\cdot\mid o_i^t,\hat z_i^t)$.

HIQL-CTDE does not impose an agent-wise decomposition of
$\phi^{\mathrm{glob}}$ into the local encoders
$\phi_i^{\mathrm{loc}}$; instead, the two components are
connected at the policy-learning stage through the scalar
team-derived weights. Specifically, with
$\bar w_t^{h,\ell}=\operatorname{sg}[w_t^{h,\ell}]$ and
$\bar z_i^{t+k}
=\operatorname{sg}[z_i^{t+k}]$, where $\operatorname{sg}$ denotes stop-gradient, the hierarchical policy
objectives are
\begin{equation}
\begin{aligned}
\mathcal L_{h,i}
&=
-
\mathbb E_{\mathcal D}
\left[
\bar w_t^h
\log
\pi_i^h
\left(
\bar z_i^{t+k}\mid o_i^t,g_i
\right)
\right],
\\
\mathcal L_{\ell,i}
&=
-
\mathbb E_{\mathcal D}
\left[
\bar w_t^\ell
\log
\pi_i^\ell
\left(
a_i^t\mid o_i^t,\bar z_i^{t+k}
\right)
\right].
\end{aligned}
\label{eq:hiql-policy-objectives}
\end{equation}
Since the hindsight latent is treated as fixed in both
objectives,
\begin{equation}
\nabla_{\theta_{\phi_i^{\mathrm{loc}}}}
\mathcal L_{h,i}
=
0,
\qquad
\nabla_{\theta_{\phi_i^{\mathrm{loc}}}}
\mathcal L_{\ell,i}
=
0.
\label{eq:local-encoder-gradients}
\end{equation}
Hence, the centralized value objective learns
$\phi^{\mathrm{glob}}$, while the hierarchical policy
objectives use the local hindsight representation without
providing a policy gradient to $\phi_i^{\mathrm{loc}}$.

\section{Method}
\label{sec:method}
\subsection{Motivation}
\label{sec:motivation}

The extension of HIQL to HIQL-CTDE changes how the latent subgoal representation receives supervision. In the
original HIQL formulation, the representation used by the
hierarchical policy is also involved in goal-conditioned value
learning. This allows the value objective to shape it
even when it is treated as fixed during policy optimization.
This connection changes in HIQL-CTDE. Team-value learning uses
joint information through the global encoder
$\phi^{\mathrm{glob}}$, whereas the decentralized hierarchy is trained using the local hindsight latent
$z_i^{t+k}
=
\phi_i^{\mathrm{loc}}(o_i^t,o_i^{t+k})$.
As a result, the value-learning signal that shapes
$\phi^{\mathrm{glob}}$ does not directly train
$\phi_i^{\mathrm{loc}}$. Meanwhile,
Eq.~\eqref{eq:local-encoder-gradients} shows that neither the
high- nor the low-level policy objective provides a gradient to
$\phi_i^{\mathrm{loc}}$.

The centralized evaluator influences policy learning through team-aware regression weights.
$V^{\mathrm{team}}(\mathbf{o},\mathbf{g})$ measures progress
toward the team goal rather than evaluating alternative joint
actions. The resulting weights in
Eq.~\eqref{eq:hiql-team-weights} only determine how strongly
hindsight samples influence learning, but do not specify which
local information from $o_i^{t+k}$ should be preserved for
subsequent action generation. 
What is missing is a learning objective that
directly relates the local latent representation to action
generation while retaining the team-level weighting supplied by
the centralized evaluator. Figure~\ref{fig:framework} summarizes the resulting
progression: shared team-aware weighting is paired with no
local-encoder update in HIQL-CTDE, direct dataset-action
supervision in PGLS-Direct, or reference-guided transfer from
uncompressed local hindsight in PGLS.

\subsection{Direct Policy Supervision}
\label{sec:direct_supervision}

A direct way to couple local representation learning with
action generation is to jointly optimize the local encoder
and low-level policy under the same team-weighted
policy-extraction objective:
\begin{equation}
\mathcal L_{\mathrm{dir},i}
=
-
\mathbb E_{\mathcal D}
\left[
\bar w_t^\ell
\log
\pi_i^\ell
\left(
a_i^t
\mid
o_i^t,
\phi_i^{\mathrm{loc}}(o_i^t,o_i^{t+k})
\right)
\right],
\label{eq:direct_supervision}
\end{equation}
where $\bar w_t^\ell$ is the fixed team-aware weight defined
by the HIQL-CTDE objective.
Unlike the baseline policy-extraction objective, which treats
the local hindsight latent as a fixed conditioning variable,
Eq.~\eqref{eq:direct_supervision} preserves the differentiable
connection between the local encoder and low-level policy.
This team-weighted action supervision trains
$\pi_i^\ell$ to generate actions from the latent subgoal while
simultaneously shaping $\phi_i^{\mathrm{loc}}$ to retain
information relevant to decentralized action generation.

We refer to this formulation as PGLS-Direct. The
centralized value learner, the team-aware weighting mechanism, and
the hierarchical execution architecture remain unchanged, which
isolates the contribution of policy-guided local
representation learning.
PGLS-Direct nevertheless uses each individual dataset action as
its supervision target. Although this grounds the local latent
representation in action generation, the target also contains
action variation that may not be predictable from the
uncompressed local hindsight context. PGLS instead
introduces a training-only reference policy conditioned on
$(o_i^t,o_i^{t+k})$ to capture the corresponding weighted
conditional behavior.

\subsection{Reference-Guided Latent Subgoal Learning}
\label{sec:reference_guided_learning}

To preserve the action information available before local
hindsight compression, PGLS introduces a training-only
reference policy conditioned on the uncompressed local
hindsight context. For each agent, the reference policy is
optimized using the same team-aware weight employed in
low-level policy extraction:
\begin{equation}
\mathcal L_{\mathrm{ref},i}
=
-
\mathbb E_{\mathcal D}
\left[
\bar w_t^\ell
\log
\pi_i^{\mathrm{ref}}
\left(
a_i^t
\mid
o_i^t,o_i^{t+k}
\right)
\right].
\label{eq:reference_loss}
\end{equation}
Because it directly observes $(o_i^t,o_i^{t+k})$, the
reference policy estimates the weighted conditional action
mean available before the hindsight context is compressed
into $z_i^{t+k}$. Using the same team-aware weight further
aligns this behavioral reference with the transition preference
induced by the centralized team evaluator. The reference is
used only during training and does not participate in
hierarchical decision making or decentralized execution.

During training, the reference distribution provides a
behavioral target for the latent-conditioned low-level policy.
We define the corresponding Kullback--Leibler (KL)
policy-guidance objective as
\begin{align}
&\mathcal L_{\mathrm{PG},i}
\label{eq:PGLS_guidance}\\
=& \mathbb E_{\mathcal D}\Bigl[\bar w_t^\ell D_{\mathrm{KL}}\!\Bigl(\operatorname{sg}\!\bigl[\pi_i^{\mathrm{ref}}(\cdot\mid o_i^t,o_i^{t+k})\bigr]\Big\|\,\pi_i^\ell(\cdot\mid o_i^t,z_i^{t+k})\Bigr)\Bigr]
\nonumber\\
=&\frac{1}{2}\mathbb E_{\mathcal D}\Bigl[\bar w_t^\ell\bigl\|\mu_i^\ell(o_i^t,z_i^{t+k})-\operatorname{sg}\!\bigl[\mu_i^{\mathrm{ref}}(o_i^t,o_i^{t+k})\bigr]\bigr\|_{\Sigma^{-1}}^2\Bigr].\nonumber
\end{align}
The second equality follows because the reference and
low-level policies are Gaussian with the same fixed covariance
$\Sigma$, in which case their conditional KL divergence
equals half the squared Mahalanobis distance
between their means. In our implementation, $\Sigma=I$, and we use the
corresponding squared Euclidean mean-matching loss
$\widetilde{\mathcal L}_{\mathrm{PG},i}
=2\mathcal L_{\mathrm{PG},i}$.

Since
$z_i^{t+k}
=
\phi_i^{\mathrm{loc}}(o_i^t,o_i^{t+k})$
remains differentiable, gradients from
Eq.~\eqref{eq:PGLS_guidance} propagate through the
latent-conditioned low-level policy into the local encoder.
The guidance objective jointly updates
$\pi_i^\ell$ and $\phi_i^{\mathrm{loc}}$. The reference output
is treated as fixed only within the matching objective, while
the reference policy itself is optimized through
Eq.~\eqref{eq:reference_loss}. The complete PGLS training objective for each agent is
\begin{equation}
\begin{aligned}
\mathcal L_i^{\mathrm{PGLS}}
={}&\mathcal L_V^{\mathrm{team}}
+\mathcal L_{h,i}+\mathcal L_{\ell,i}\\
&+\lambda_{\mathrm{ref}}\mathcal L_{\mathrm{ref},i}
+\lambda_{\mathrm{PG}}\widetilde{\mathcal L}_{\mathrm{PG},i}.
\end{aligned}
\label{eq:pgls_total_loss}
\end{equation}
where $\lambda_{\mathrm{ref}}=\lambda_{\mathrm{PG}}=1$
by default. The original low-level objective retains
the stop-gradient on the local latent, and all
objectives are optimized jointly. 
Accordingly, the reference-guided formulation is designed to
preserve action information that is predictable before compression
while avoiding direct reliance on residual variation in each
dataset action. 

\subsection{Action-Residual Filtering by Reference Guidance}
\label{sec:reference_analysis}

PGLS-Direct and PGLS use the same offline transitions and
the same per-transition team-aware weighting, but differ in
the target used to train the local latent representation.
The direct objective in Eq.~\eqref{eq:direct_supervision}
uses the dataset action directly, whereas the guidance
objective in Eq.~\eqref{eq:PGLS_guidance} uses the reference
output, held fixed within the matching loss, learned from the
uncompressed local hindsight context by
Eq.~\eqref{eq:reference_loss}.

We compare the scale-normalized single-transition gradients of
Eqs.~\eqref{eq:direct_supervision} and
\eqref{eq:PGLS_guidance} with respect to
$\theta_{\phi_i^{\mathrm{loc}}}$ under uniform sampling, with
each team-aware weight held fixed. Denote these gradients by
$\widehat{\mathbf g}_i^{\mathrm{dir}}$ and
$\widehat{\mathbf g}_i^{\mathrm{ref}}$, respectively. The implemented guidance gradient is divided by $2$
to match the KL-based gradient in
Eq.~\eqref{eq:PGLS_guidance}.

\begin{theorem}
[Expected-Gradient Preservation and Action-Residual Filtering]
\label{thm:pgls-action-residual}
Suppose the two Gaussian policies use the same fixed
covariance, the reference mean realizes the population-optimal
team-weighted conditional mean of $a_i^t$ given
$(o_i^t,o_i^{t+k})$, and the relevant second moments are finite.
At any common parameter state,
\begin{equation}
\mathbb E_{\mathcal D}
\left[
\widehat{\mathbf g}_i^{\mathrm{dir}}
\right]
=
\mathbb E_{\mathcal D}
\left[
\widehat{\mathbf g}_i^{\mathrm{ref}}
\right].
\label{eq:expected-gradient-preservation}
\end{equation}
In particular, define the gradient component that distinguishes
direct supervision from reference guidance as
\begin{equation}
\widehat{\mathbf g}_i^{\mathrm{res}}
\triangleq
\widehat{\mathbf g}_i^{\mathrm{dir}}
-
\widehat{\mathbf g}_i^{\mathrm{ref}}.
\label{eq:action-residual-gradient}
\end{equation}
Then
\begin{equation}
\widehat{\mathbf g}_i^{\mathrm{dir}}
=
\widehat{\mathbf g}_i^{\mathrm{ref}}
+
\widehat{\mathbf g}_i^{\mathrm{res}},
\qquad
\mathbb E_{\mathcal D}
\left[
\widehat{\mathbf g}_i^{\mathrm{res}}
\right]
=
\mathbf 0.
\label{eq:action-residual-decomposition}
\end{equation}

\end{theorem}

Theorem~\ref{thm:pgls-action-residual} characterizes the
optimization effect of reference guidance, while the proof
is given in the appendix. Under an ideal weighted reference,
PGLS-Direct and PGLS have the same expected scale-normalized
local-encoder gradient. Reference guidance filters out the
zero-mean weighted action-residual component while retaining
the shared expected gradient. 

\paragraph{Extension to Conditional-Flow Policies.}
For multimodal action distributions, PGLS replaces Gaussian
mean matching with conditional vector-field matching.
Given $a_i^0\sim\mathcal{N}(0,I)$ and
$u\sim\mathcal{U}(0,1)$, we construct the interpolation
$a_i^u=(1-u)a_i^0+ua_i^t$.
The guidance objective is
\begin{equation}
\begin{aligned}
\mathcal L_{\mathrm{VFD},i}
=\mathbb E\Big[
&\bar w_t^\ell
\big\|v_{\theta_i}^{\ell}(a_i^u,u,o_i^t,z_i^{t+k})\\
&-\operatorname{sg}\big[
v_{\eta_i}^{\mathrm{raw}}(a_i^u,u,o_i^t,o_i^{t+k})
\big]\big\|_2^2\Big].
\end{aligned}
\label{eq:flow_pgls}
\end{equation}
Both fields retain their team-weighted flow-matching
objectives, with the local encoder updated through
both student flow matching and vector-field distillation.
We refer to this extension as Flow-PGLS; the full
formulation is provided in the appendix.
\begin{figure}[t]
\centering
\includegraphics[width=\columnwidth]{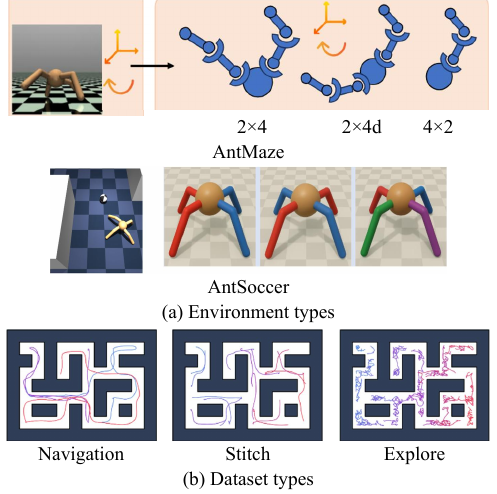}
\caption{AntMaze and AntSoccer environments, the three offline dataset types, and the $2\times4$, diagonal $2\times4d$, and $4\times2$ agent factorizations.}
\label{fig:experimental-settings}
\end{figure}

\section{Experiments}
\label{sec:experiments}
\subsection{Experimental Setup}
\begin{table*}[t]
\centering
\small
\setlength{\tabcolsep}{2.4pt}
\begin{tabular}{lllcccccccc}
\toprule
Dataset
& Maze
& Agents
& IHIQL
& ICRL
& GCMBC
& GCOMIGA
& GCOMAR
& HIQL-CTDE
& PGLS-Direct
& PGLS \\
\midrule

\multirow{6}{*}{Navigate}
& Medium & $2\times4$
& 94.6 $\pm$ 1.3
& 93.2 $\pm$ 2.1
& 24.7 $\pm$ 3.0
& 6.1 $\pm$ 0.9
& 6.8 $\pm$ 0.7
& 87.0 $\pm$ 2.4
& \textbf{95.8 $\pm$ 0.6}
& 95.3 $\pm$ 2.5 \\

\cmidrule(lr){2-11}

& Large & $2\times4$
& 87.7 $\pm$ 1.9
& 82.8 $\pm$ 3.7
& 16.5 $\pm$ 2.6
& 2.3 $\pm$ 0.5
& 2.4 $\pm$ 0.3
& 51.7 $\pm$ 5.0
& 86.2 $\pm$ 1.2
& \textbf{89.3 $\pm$ 2.9} \\

\cmidrule(lr){2-11}

& \multirow{3}{*}{Giant}
& $2\times4$
& 52.3 $\pm$ 4.6
& 15.9 $\pm$ 2.9
& 0.0 $\pm$ 0.0
& 0.0 $\pm$ 0.0
& 0.0 $\pm$ 0.0
& 2.3 $\pm$ 1.2
& 44.6 $\pm$ 3.0
& \textbf{62.2 $\pm$ 2.7} \\

& & $2\times4d$
& 53.8 $\pm$ 2.6
& 13.7 $\pm$ 5.8
& 0.0 $\pm$ 0.0
& 0.0 $\pm$ 0.0
& 0.3 $\pm$ 0.2
& 2.1 $\pm$ 0.9
& 42.0 $\pm$ 5.0
& \textbf{65.2 $\pm$ 2.8} \\

& & $4\times2$
& 33.1 $\pm$ 4.6
& 6.1 $\pm$ 1.9
& 0.0 $\pm$ 0.0
& 0.0 $\pm$ 0.0
& 0.3 $\pm$ 0.2
& 0.3 $\pm$ 0.3
& 29.6 $\pm$ 4.5
& \textbf{43.0 $\pm$ 1.3} \\

\cmidrule(lr){2-11}

& Teleport & $2\times4$
& 47.1 $\pm$ 1.6
& \textbf{50.6 $\pm$ 2.1}
& 24.8 $\pm$ 3.1
& 10.3 $\pm$ 2.0
& 6.2 $\pm$ 1.1
& 20.6 $\pm$ 6.2
& 46.2 $\pm$ 2.8
& 43.6 $\pm$ 2.7 \\

\midrule

\multirow{6}{*}{Stitch}
& Medium & $2\times4$
& \textbf{94.1 $\pm$ 1.5}
& 65.2 $\pm$ 3.6
& 44.1 $\pm$ 1.5
& 3.7 $\pm$ 1.0
& 19.6 $\pm$ 1.2
& 31.1 $\pm$ 7.9
& 93.0 $\pm$ 2.2
& 93.6 $\pm$ 1.3 \\

\cmidrule(lr){2-11}

& Large & $2\times4$
& \textbf{79.8 $\pm$ 2.0}
& 8.9 $\pm$ 1.7
& 0.8 $\pm$ 0.6
& 0.4 $\pm$ 0.4
& 5.2 $\pm$ 2.5
& 13.5 $\pm$ 3.5
& 61.0 $\pm$ 4.0
& 76.0 $\pm$ 6.6 \\

\cmidrule(lr){2-11}

& \multirow{3}{*}{Giant}
& $2\times4$
& 5.3 $\pm$ 3.4
& 0.0 $\pm$ 0.0
& 0.0 $\pm$ 0.0
& 0.0 $\pm$ 0.0
& 0.0 $\pm$ 0.0
& 0.0 $\pm$ 0.0
& 4.2 $\pm$ 1.0
& \textbf{21.8 $\pm$ 5.0} \\

& & $2\times4d$
& 0.8 $\pm$ 0.7
& 0.0 $\pm$ 0.0
& 0.0 $\pm$ 0.0
& 0.0 $\pm$ 0.0
& 0.0 $\pm$ 0.0
& 0.0 $\pm$ 0.0
& 3.1 $\pm$ 1.8
& \textbf{19.8 $\pm$ 6.9} \\

& & $4\times2$
& 0.3 $\pm$ 0.2
& 0.0 $\pm$ 0.0
& 0.0 $\pm$ 0.0
& 0.0 $\pm$ 0.0
& 0.0 $\pm$ 0.0
& 0.0 $\pm$ 0.0
& 2.0 $\pm$ 1.2
& \textbf{8.7 $\pm$ 3.4} \\

\cmidrule(lr){2-11}

& Teleport & $2\times4$
& \textbf{38.1 $\pm$ 1.7}
& 33.1 $\pm$ 2.4
& 26.4 $\pm$ 3.7
& 10.9 $\pm$ 2.1
& 5.9 $\pm$ 2.8
& 19.7 $\pm$ 2.0
& 32.6 $\pm$ 3.9
& 33.8 $\pm$ 2.7 \\

\midrule

\multirow{3}{*}{Explore}
& Medium & $2\times4$
& 34.0 $\pm$ 6.5
& 1.4 $\pm$ 0.5
& 1.5 $\pm$ 0.6
& 2.0 $\pm$ 0.8
& 0.0 $\pm$ 0.0
& 14.9 $\pm$ 9.0
& \textbf{44.6 $\pm$ 7.6}
& \textbf{44.6 $\pm$ 10.4} \\

\cmidrule(lr){2-11}

& Large & $2\times4$
& 5.7 $\pm$ 2.0
& 0.0 $\pm$ 0.0
& 0.0 $\pm$ 0.0
& 0.5 $\pm$ 0.2
& 0.0 $\pm$ 0.0
& 1.0 $\pm$ 1.0
& 6.3 $\pm$ 2.2
& \textbf{9.6 $\pm$ 5.4} \\

\cmidrule(lr){2-11}

& Teleport & $2\times4$
& 35.9 $\pm$ 4.7
& 17.3 $\pm$ 7.4
& 2.7 $\pm$ 0.8
& 3.2 $\pm$ 1.5
& 0.0 $\pm$ 0.0
& 8.4 $\pm$ 6.7
& \textbf{48.2 $\pm$ 2.9}
& 36.2 $\pm$ 6.0 \\

\midrule

\multicolumn{3}{l}{Average (15)}
& 44.17
& 25.88
& 9.43
& 2.63
& 3.11
& 16.84
& 42.63
& \textbf{49.51} \\

\multicolumn{3}{l}{Full Average (33)}
& 50.51
& 32.05
& 13.03
& 3.79
& 4.19
& 22.28
& 50.13
& \textbf{54.30} \\
\bottomrule
\end{tabular}
\caption{
Success rates on MangoBench AntMaze settings.
Per-configuration results are mean $\pm$ standard deviation (\%) over five seeds. Average (15) covers the 15 listed configurations,
while Full Average covers all 33 configurations
in the appendix.
}
\label{tab:antmaze-main}
\end{table*}

\begin{figure*}[t]
    \centering
    \includegraphics[width=\textwidth]{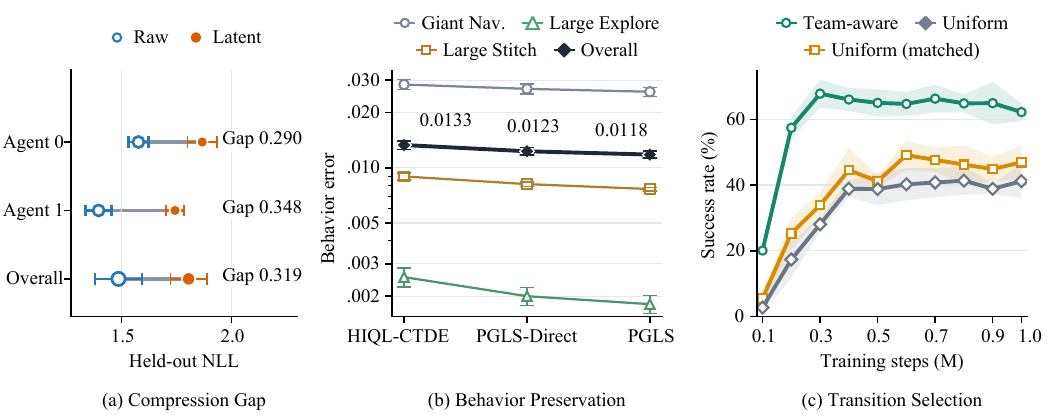}
    \caption{Mechanism analysis. (a) Held-out action prediction before and after compression using the HIQL-CTDE local encoder on AntMaze Giant-Navigate ($2\times4$). (b) Mean squared error (MSE) between the shared
raw-context reference and latent-conditioned action
means on Giant-Navigate, Large-Stitch, and
Large-Explore; diamonds denote averages. (c) Team-advantage weighting against scale-matched and unit-weight controls on AntMaze Giant-Navigate ($2\times4$). Error bars and shading show standard deviations over five seeds. Overall in (a) pools all ten observations from the two agents.}
    \label{fig:mechanism-ablation}
\end{figure*}
\paragraph{Tasks and Protocol.}
We evaluate PGLS on the two locomotion suites of MangoBench \cite{wang2026mangobench}: AntMaze and AntSoccer. In AntMaze, the eight
actuated joints of a single Ant are partitioned among
cooperative agents. We consider three agent factorizations
($2\times4$, diagonal $2\times4d$, and $4\times2$).
Across $45$ configurations ($33$ AntMaze and $12$ AntSoccer),
we test 
the performance under long trajectories, compositional
fragments, and broad noisy coverage. AntSoccer combines
locomotion and ball navigation in Arena and obstacle-rich
Medium layouts; its Navigate and Stitch datasets are used to
compare Gaussian and conditional-flow policies. All methods
train for one million gradient steps. For each seed, we evaluate five goals with $50$ episodes per goal and report the mean and standard deviation over five seeds. Execution uses only local
observations and goals. Tables~\ref{tab:antmaze-main} and
\ref{tab:antsoccer_results} report selected configurations
and aggregate results across all $45$ configurations,
with complete configuration-level results provided
in the appendix.
\paragraph{Baselines and Compared Variants.}
We compare against GCMBC, ICRL, IHIQL, GCOMIGA, and GCOMAR
\cite{ghosh2021learning,eysenbach2022contrastive,
park2023hiql,wang2023offline,pan2022plan}.
These baselines cover decentralized behavior cloning,
contrastive goal-conditioned learning, hierarchical policy
learning, and centralized coordination. HIQL-CTDE is the
hierarchical CTDE backbone. PGLS-Direct trains the
local latent with the team-weighted action objective, while
PGLS adds the training-only behavioral reference.
All methods use the same offline datasets, training
budget, and evaluation protocol, following the
baseline-specific MangoBench settings \cite{wang2026mangobench}.
On AntSoccer, Flow-PGLS replaces the Gaussian
low-level policy with a conditional flow policy.

\begin{table*}[t]
\centering
\small
\setlength{\tabcolsep}{2pt}
\begin{tabular}{lcccccccccc}
\toprule
Task
& IHIQL
& ICRL
& GCMBC
& GCOMIGA
& GCOMAR
& \shortstack{HIQL-\\CTDE}
& \shortstack{PGLS-\\Direct}
& PGLS
& \shortstack{Flow-PGLS-\\Direct}
& \shortstack{Flow-\\PGLS} \\
\midrule

Arena-Navigate
& 39.3 $\pm$ 1.6
& 12.8 $\pm$ 2.5
& 2.7 $\pm$ 0.3
& 0.0 $\pm$ 0.0
& 0.0 $\pm$ 0.0
& 3.6 $\pm$ 1.8
& 31.8 $\pm$ 2.3
& 23.9 $\pm$ 3.1
& 40.2 $\pm$ 1.7
& \textbf{43.3 $\pm$ 1.1} \\

Arena-Stitch
& 7.5 $\pm$ 1.1
& 0.2 $\pm$ 0.2
& 13.8 $\pm$ 1.4
& 0.0 $\pm$ 0.0
& 0.0 $\pm$ 0.0
& 0.2 $\pm$ 0.2
& 11.0 $\pm$ 3.4
& 8.9 $\pm$ 2.1
& 11.9 $\pm$ 0.7
& \textbf{15.0 $\pm$ 4.4} \\

Medium-Navigate
& 6.2 $\pm$ 0.9
& 0.6 $\pm$ 0.4
& 2.7 $\pm$ 1.0
& 0.0 $\pm$ 0.0
& 0.0 $\pm$ 0.0
& 0.8 $\pm$ 0.4
& 7.9 $\pm$ 2.4
& 8.2 $\pm$ 1.8
& \textbf{10.1 $\pm$ 0.6}
& 8.8 $\pm$ 1.0 \\

Medium-Stitch
& 2.0 $\pm$ 0.8
& 0.0 $\pm$ 0.0
& 1.8 $\pm$ 0.5
& 0.0 $\pm$ 0.0
& 0.0 $\pm$ 0.0
& 0.2 $\pm$ 0.2
& 5.0 $\pm$ 1.9
& 2.7 $\pm$ 0.5
& 5.2 $\pm$ 0.5
& \textbf{5.3 $\pm$ 1.4} \\

\midrule

Average (4)
& 13.75
& 3.40
& 5.25
& 0.00
& 0.00
& 1.20
& 13.93
& 10.93
& 16.85
& \textbf{18.10} \\

Full Average (12)
& 10.93
& 2.60
& 4.71
& 0.00
& 0.00
& 1.15
& 10.89
& 8.38
& 14.97
& \textbf{15.16} \\

\bottomrule
\end{tabular}
\caption{
Success rates on AntSoccer with the
$2\times4$ factorization.
Per-configuration results are mean $\pm$ standard deviation (\%) over five seeds. 
Average (4) covers the four listed configurations,
while Full Average covers all 12 configurations
in the appendix.
}
\label{tab:antsoccer_results}
\end{table*}

\subsection{Results and Analysis}
\label{sec:results}

\paragraph{Overall AntMaze Performance.}
Table~\ref{tab:antmaze-main} reports AntMaze results for all
Giant factorizations and the standard $2\times4$ factorization
elsewhere, together with aggregate results across all $33$ configurations in the appendix. Relative to the HIQL-CTDE backbone, PGLS-Direct
and PGLS raise average
success from $22.28\%$ to $50.13\%$ and $54.30\%$,
respectively. This large recovery shows that
action-guided supervision is important for learning the local
latent subgoal. PGLS achieves the highest overall average, with win/tie/loss counts of $23/2/8$ against PGLS-Direct and $23/0/10$ against IHIQL. 

The
advantage of reference guidance is most apparent on the difficult Giant tasks, where PGLS improves upon PGLS-Direct by $15.87\%$ on average across all six Navigate and Stitch configurations. For
example, on Giant-Navigate with the $4\times2$ factorization,
PGLS reaches $43.0\%$ success, compared with $29.6\%$ for
PGLS-Direct and $0.3\%$ for HIQL-CTDE. Similar gains appear
under the other Giant factorizations and on Giant-Stitch,
where HIQL-CTDE largely fails but PGLS retains nontrivial
performance. PGLS-Direct remains stronger in eight of the $33$ settings,
including all three Explore-Teleport configurations,
indicating that the benefit of reference guidance is
task-dependent. Both variants remain competitive on Medium and Large tasks, while IHIQL and ICRL show comparable results on several easier or Teleport tasks. Overall, the
gains of PGLS concentrate where longer horizons and complex coordination requirements place greater demands on the local subgoal
representation.

\paragraph{Mechanism Analysis.}
\label{sec:mechanism}
Figure~\ref{fig:mechanism-ablation} examines the two mechanisms
underlying PGLS: preserving behavior through local latent
compression and selecting relevant hindsight samples through
team-aware weighting. Held-out negative log-likelihood (NLL;
lower is better) exposes what compression removes: the
latent-minus-raw gap is $0.290$ and $0.348$ for the two agents,
or $0.319$ overall. Using a shared
raw-context predictor, the action-mean MSE falls from $0.0133$
for HIQL-CTDE to $0.0123$ for PGLS-Direct and $0.0118$ for
PGLS, with the same ordering on all three tasks. These results indicate that direct action supervision improves behavioral preservation, while reference guidance further improves the behavioral match before and after compression. 

On Giant-Navigate, team-aware weighting reaches about $62\%$
success, compared with $47\%$ for scale-matched uniform
weighting and $41\%$ for unit weighting. These results support the role of centralized advantages
in prioritizing locally useful hindsight experience. 

To examine whether adding supervision alone is sufficient
for local representation learning, we compare auxiliary
local-value and action-prediction objectives.
On Giant-Stitch ($2\times4$), auxiliary local-value
supervision achieves $0.48\%$ success, compared with
$4.2\%$ for PGLS-Direct and $21.8\%$ for PGLS.
On Giant-Navigate ($2\times4$), auxiliary action
prediction achieves $31.2\%$, compared with $44.6\%$
for PGLS-Direct and $62.2\%$ for PGLS.
These comparisons highlight the importance of how
supervision is coupled to local representation learning.

We also assess behavioral alignment and subgoal executability.
On Giant-Navigate, PGLS reduces the reference KL
from $0.211$ to $0.165$ compared with PGLS-Direct.
To evaluate subgoal executability independently of
high-level prediction, we encode identical hindsight
waypoints and execute the low-level policies with
fixed latents for $25$ environment steps.
Across five seeds, PGLS improves arrival rates
from $9.44\%$ to $32.48\%$ on Giant-Navigate and
from $38.35\%$ to $52.40\%$ on Large-Stitch.

\paragraph{Conditional-Flow Extension.}
Table~\ref{tab:antsoccer_results} compares Gaussian and
conditional-flow policies under direct and reference-guided
supervision, with aggregate results across all $12$
AntSoccer configurations. Replacing Gaussian policies
with conditional flows raises average success from
$10.89\%$ to $14.97\%$ for PGLS-Direct and from
$8.38\%$ to $15.16\%$ for PGLS.
The benefit of reference guidance is concentrated on
the Arena layouts, whereas Flow-PGLS-Direct generally
performs better on Medium layouts.
Both flow variants outperform IHIQL, whose full-benchmark
average is $10.93\%$.
With the original stop-gradient retained, HIQL-CTDE
with a flow policy achieves only $2.20\%$ average
success across the four standard $2\times4$ settings,
highlighting the importance of local representation
supervision beyond policy expressiveness.

Notably, improved behavioral preservation does not necessarily
translate into better closed-loop execution.
On Arena-Navigate, Gaussian PGLS achieves lower offline
action MSE than PGLS-Direct ($0.158$ vs.~$0.178$),
yet matched rollouts reveal weaker post-contact ball
transport. Similarly, on Explore-Teleport, both methods
approach the portal, but PGLS enters it less frequently
($75.94\%$ vs.~$84.53\%$).

\section{Conclusion}

We have introduced PGLS, connecting centralized team
evaluation with decentralized latent subgoal learning via
team-aware weighting and a training-only raw-context
reference. Experiments show clear gains over HIQL-CTDE,
particularly on challenging Giant and Stitch tasks. Mechanism
analyses indicate complementary roles: reference guidance
preserves locally actionable behavior through hindsight
compression, whereas weighting prioritizes transitions by
team-level utility. Together, these findings
support policy-guided behavioral preservation as a link between
centralized training and decentralized hierarchical control.

\section*{Acknowledgments}

This work was supported in part by the National Key
Research and Development Program of China under
Grant 2024YFE0200600 and in part by the Zhejiang
Provincial Major Science and Technology Program
(Jianbing Project) under Grant 2026C01034.
\FloatBarrier
\bibliography{aaai2027}

@inproceedings{schaul2015universal,
  title={Universal value function approximators},
  author={Schaul, Tom and Horgan, Daniel and Gregor, Karol and Silver, David},
  booktitle={Proceedings of the International Conference on Machine Learning},
  pages={1312--1320},
  volume={37},
  series={Proceedings of Machine Learning Research},
  year={2015},
  publisher={PMLR}
}

@inproceedings{andrychowicz2017hindsight,
  title={Hindsight experience replay},
  author={Andrychowicz, Marcin and Wolski, Filip and Ray, Alex and Schneider, Jonas and Fong, Rachel and Welinder, Peter and McGrew, Bob and Tobin, Josh and Abbeel, Pieter and Zaremba, Wojciech},
  booktitle={Advances in Neural Information Processing Systems},
  volume={30},
  pages={5048--5058},
  year={2017}
}

@inproceedings{kumar2020conservative,
  title={Conservative q-learning for offline reinforcement learning},
  author={Kumar, Aviral and Zhou, Aurick and Tucker, George and Levine, Sergey},
  booktitle={Advances in Neural Information Processing Systems},
  volume={33},
  pages={1179--1191},
  year={2020}
}

@inproceedings{kostrikov2022offline,
  title     = {Offline Reinforcement Learning with Implicit {Q}-Learning},
  author    = {Kostrikov, Ilya and Nair, Ashvin and Levine, Sergey},
  booktitle = {International Conference on Learning Representations},
  year      = {2022}
}

@inproceedings{eysenbach2022contrastive,
  title={Contrastive learning as goal-conditioned reinforcement learning},
  author={Eysenbach, Benjamin and Zhang, Tianjun and Levine, Sergey and Salakhutdinov, Russ R},
  booktitle={Advances in Neural Information Processing Systems},
  volume={35},
  pages={35603--35620},
  year={2022}
}

@inproceedings{ghosh2021learning,
  title={Learning to Reach Goals via Iterated Supervised Learning},
  author={Ghosh, Dibya and Gupta, Abhishek and Reddy, Ashwin and Fu, Justin and Devin, Coline Manon and Eysenbach, Benjamin and Levine, Sergey},
  booktitle={International Conference on Learning Representations},
  year={2021}
}

@inproceedings{park2025ogbench,
  title={{OGBench}: Benchmarking Offline Goal-Conditioned {RL}},
  author={Park, Seohong and Frans, Kevin and Eysenbach, Benjamin and Levine, Sergey},
  booktitle={International Conference on Learning Representations},
  year={2025}
}

@inproceedings{myers2025offline,
  title={Offline Goal-Conditioned Reinforcement Learning with Quasimetric Representations},
  author={Myers, Vivek and Zheng, Bill and Eysenbach, Benjamin and Levine, Sergey},
  booktitle={Advances in Neural Information Processing Systems},
  volume={38},
  pages={19654--19679},
  year={2025}
}

@article{sutton1999between,
  title={Between MDPs and semi-MDPs: A framework for temporal abstraction in reinforcement learning},
  author={Sutton, Richard S and Precup, Doina and Singh, Satinder},
  journal={Artificial intelligence},
  volume={112},
  number={1-2},
  pages={181--211},
  year={1999},
  publisher={Elsevier}
}

@inproceedings{levy2019learning,
  title     = {Learning Multi-Level Hierarchies with Hindsight},
  author    = {Levy, Andrew and Konidaris, George and Platt, Robert and Saenko, Kate},
  booktitle = {International Conference on Learning Representations},
  year      = {2019}
}

@inproceedings{nachum2018data,
  title={Data-efficient hierarchical reinforcement learning},
  author={Nachum, Ofir and Gu, Shixiang Shane and Lee, Honglak and Levine, Sergey},
  booktitle={Advances in Neural Information Processing Systems},
  volume={31},
  pages={3303--3313},
  year={2018}
}

@inproceedings{park2023hiql,
  title={Hiql: Offline goal-conditioned rl with latent states as actions},
  author={Park, Seohong and Ghosh, Dibya and Eysenbach, Benjamin and Levine, Sergey},
  booktitle={Advances in Neural Information Processing Systems},
  volume={36},
  pages={34866--34891},
  year={2023}
}

@article{dong2026efficient,
  title={Efficient Hierarchical Implicit Flow Q-learning for Offline Goal-conditioned Reinforcement Learning},
  author={Dong, Zhiqiang and Pang, Teng and Xu, Rongjian and Wu, Guoqiang},
  journal={arXiv preprint arXiv:2604.08960},
  year={2026}
}

@inproceedings{sunehag2018value,
  title={Value-Decomposition Networks for Cooperative Multi-Agent Learning Based on Team Reward},
  author={Sunehag, Peter and Lever, Guy and Gruslys, Audrunas and Czarnecki, Wojciech Marian and Zambaldi, Vinicius and Jaderberg, Max and Lanctot, Marc and Sonnerat, Nicolas and Leibo, Joel Z. and Tuyls, Karl and Graepel, Thore},
  booktitle={Proceedings of the International Conference on Autonomous Agents and MultiAgent Systems},
  pages={2085--2087},
  year={2018}
}

@article{rashid2020monotonic,
  title={Monotonic value function factorisation for deep multi-agent reinforcement learning},
  author={Rashid, Tabish and Samvelyan, Mikayel and De Witt, Christian Schroeder and Farquhar, Gregory and Foerster, Jakob and Whiteson, Shimon},
  journal={Journal of Machine Learning Research},
  volume={21},
  number={178},
  pages={1--51},
  year={2020}
}

@inproceedings{wang2023offline,
  title={Offline multi-agent reinforcement learning with implicit global-to-local value regularization},
  author={Wang, Xiangsen and Xu, Haoran and Zheng, Yinan and Zhan, Xianyuan},
  booktitle={Advances in Neural Information Processing Systems},
  volume={36},
  pages={52413--52429},
  year={2023}
}

@inproceedings{pan2022plan,
  title={Plan Better Amid Conservatism: Offline Multi-Agent Reinforcement Learning with Actor Rectification},
  author={Pan, Ling and Huang, Longbo and Ma, Tengyu and Xu, Huazhe},
  booktitle={Proceedings of the International Conference on Machine Learning},
  pages={17221--17237},
  volume={162},
  series={Proceedings of Machine Learning Research},
  publisher={PMLR},
  year={2022}
}

@inproceedings{wang2026mangobench,
  title={MangoBench: A Benchmark for Multi-Agent Goal-Conditioned Offline Reinforcement Learning},
  author={Wang, Yi and Zhong, Ningze and Fu, Zhiheng and Wang, Longguang and Zhang, Ye and Guo, Yulan},
  booktitle={Proceedings of the IEEE/CVF Conference on Computer Vision and Pattern Recognition},
  pages={6219--6228},
  year={2026}
}

@inproceedings{jeon2022maser,
  title={Maser: Multi-agent reinforcement learning with subgoals generated from experience replay buffer},
  author={Jeon, Jeewon and Kim, Woojun and Jung, Whiyoung and Sung, Youngchul},
  booktitle={Proceedings of the International Conference on Machine Learning},
  pages={10041--10052},
  volume={162},
  series={Proceedings of Machine Learning Research},
  year={2022},
  publisher={PMLR}
}

@inproceedings{na2024lagma,
  title     = {{LAGMA}: {LA}tent Goal-Guided Multi-Agent Reinforcement Learning},
  author    = {Na, Hyungho and Moon, Il-Chul},
  booktitle = {Proceedings of the International Conference on Machine Learning},
  pages     = {37122--37140},
  volume    = {235},
  series    = {Proceedings of Machine Learning Research},
  publisher = {PMLR},
  year      = {2024}
}

@inproceedings{hyeon2026action,
  title     = {Action-Sufficient Goal Representations},
  author    = {Hyeon, Jinu and Park, Woobin and Ahn, Hongjoon and Moon, Taesup},
  booktitle = {Proceedings of the International Conference on Machine Learning},
  volume    = {306},
  series    = {Proceedings of Machine Learning Research},
  pages     = {49233--49262},
  publisher = {PMLR},
  year      = {2026}
}

@inproceedings{chen2021latent,
  title     = {Latent Goal Allocation for Multi-Agent Goal-Conditioned Self-Supervised Imitation Learning},
  author    = {Chen, Rui and Huang, Peide and Shi, Laixi},
  booktitle = {NeurIPS Workshop on Bayesian Deep Learning},
  year      = {2021},
  url       = {https://ruichen.pub/data/LGA_BDL_workshop_final_version.pdf}
}

@inproceedings{ahn2025option,
  title={Option-Aware Temporally Abstracted Value for Offline Goal-Conditioned Reinforcement Learning},
  author={Ahn, Hongjoon and Choi, Heewoong and Han, Jisu and Moon, Taesup},
  booktitle={Advances in Neural Information Processing Systems},
  volume={38},
  pages={99833--99861},
  year={2025}
}

@inproceedings{giammarino2025physics,
  title={Physics-Informed Value Learner for Offline Goal-Conditioned Reinforcement Learning},
  author={Giammarino, Vittorio and Ni, Ruiqi and Qureshi, Ahmed H.},
  booktitle={Advances in Neural Information Processing Systems},
  volume={38},
  pages={137769--137796},
  year={2025}
}

@inproceedings{kim2023imitating,
  title={Imitating Graph-Based Planning with Goal-Conditioned Policies},
  author={Kim, Junsu and Seo, Younggyo and Ahn, Sungsoo and Son, Kyunghwan and Shin, Jinwoo},
  booktitle={International Conference on Learning Representations},
  year={2023}
}

@inproceedings{chane2021goal,
  title={Goal-conditioned reinforcement learning with imagined subgoals},
  author={Chane-Sane, Elliot and Schmid, Cordelia and Laptev, Ivan},
  booktitle={Proceedings of the International Conference on Machine Learning},
  pages={1430--1440},
  volume={139},
  series={Proceedings of Machine Learning Research},
  year={2021},
  publisher={PMLR}
}

@inproceedings{kim2021landmark,
  title={Landmark-guided subgoal generation in hierarchical reinforcement learning},
  author={Kim, Junsu and Seo, Younggyo and Shin, Jinwoo},
  booktitle={Advances in Neural Information Processing Systems},
  volume={34},
  pages={28336--28349},
  year={2021}
}

@inproceedings{wang2024probabilistic,
  title={Probabilistic Subgoal Representations for Hierarchical Reinforcement Learning},
  author={Wang, Vivienne Huiling and Wang, Tinghuai and Yang, Wenyan and K{\"a}m{\"a}r{\"a}inen, Joni-Kristian and Pajarinen, Joni},
  booktitle={Proceedings of the International Conference on Machine Learning},
  volume={235},
  series={Proceedings of Machine Learning Research},
  pages={51755--51770},
  publisher={PMLR},
  year={2024}
}

@article{li2025highly,
  title={Highly valued subgoal generation for efficient goal-conditioned reinforcement learning},
  author={Li, Yao and Wang, YuHui and Tan, XiaoYang},
  journal={Neural Networks},
  volume={181},
  pages={106825},
  year={2025},
  publisher={Elsevier}
}

\clearpage
\appendix
\setcounter{table}{0}
\setcounter{figure}{0}
\setcounter{equation}{0}
\setcounter{algorithm}{0}
\renewcommand{\thetable}{S-\Roman{table}} 
\renewcommand{\thefigure}{S-\arabic{figure}} 
\renewcommand{\theequation}{S-\arabic{equation}}
\renewcommand{\thealgorithm}{S-\arabic{algorithm}}

\twocolumn[{\centering\Large\bfseries Appendix\par\bigskip}]
\newcommand{\additionalresulttables}{}

\section{Experimental and Method Details}

\begin{figure*}[!t]
\centering
\footnotesize
\begin{tabular}{@{}c@{}}
\textbf{AntMaze-Medium}\\
\includegraphics[width=0.635\textwidth]{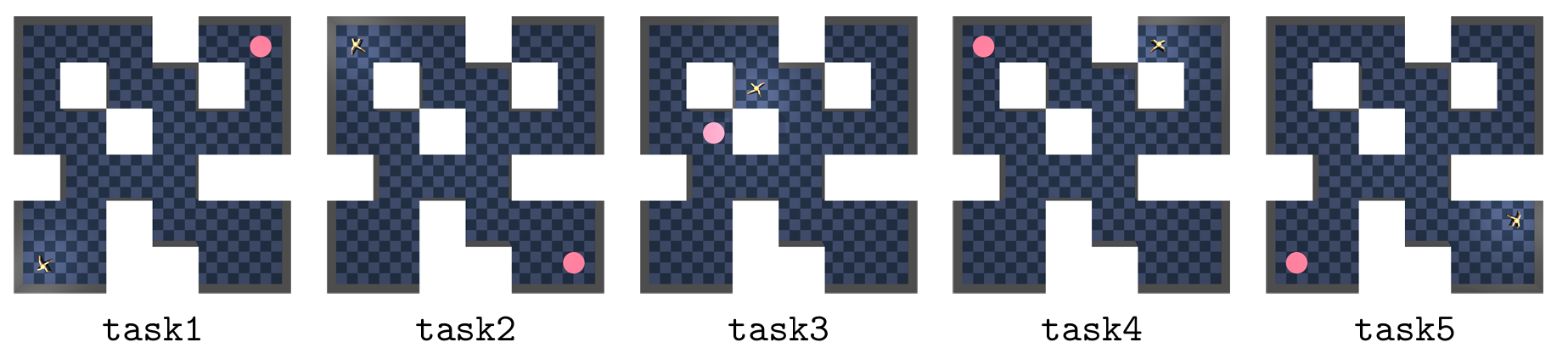} \\[2pt]
\textbf{AntMaze-Large}\\
\includegraphics[width=0.635\textwidth]{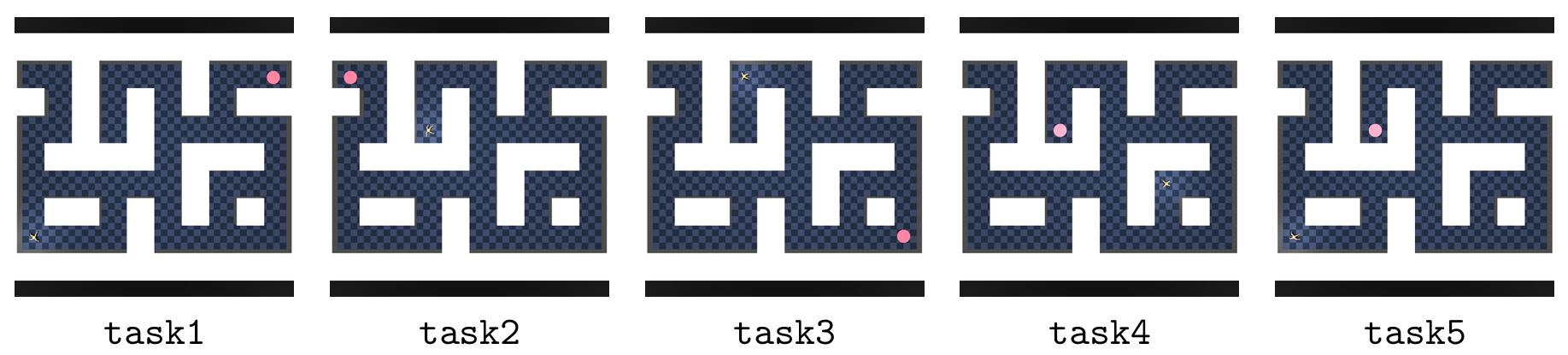} \\[2pt]
\textbf{AntMaze-Giant}\\
\includegraphics[width=0.635\textwidth]{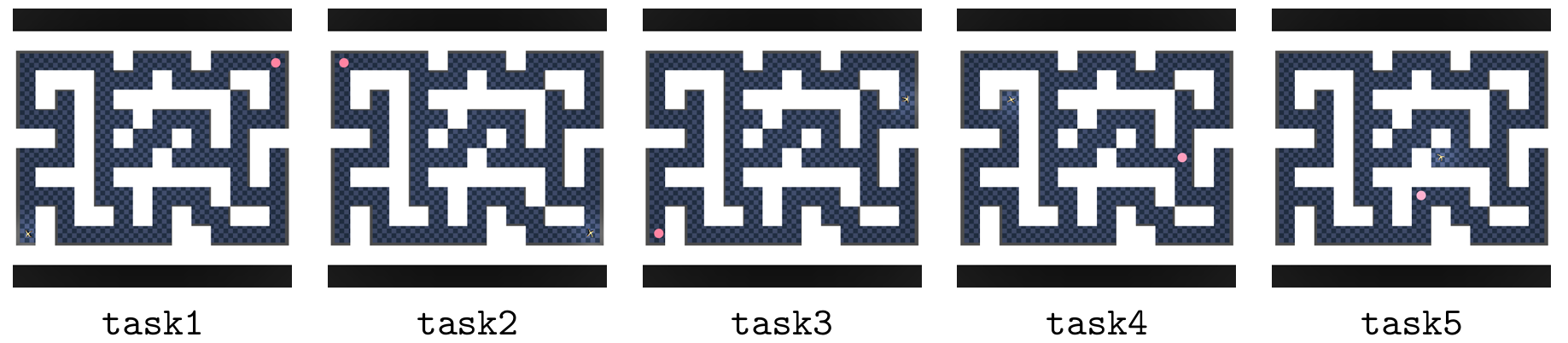} \\[2pt]
\textbf{AntMaze-Teleport}\\
\includegraphics[width=0.635\textwidth]{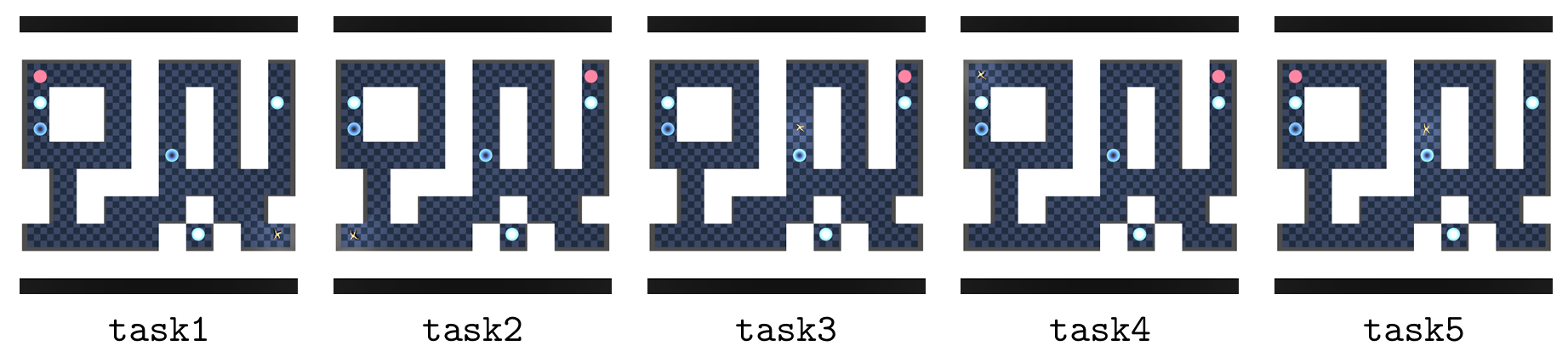} \\[2pt]
\textbf{AntSoccer-Arena}\\
\includegraphics[width=0.635\textwidth]{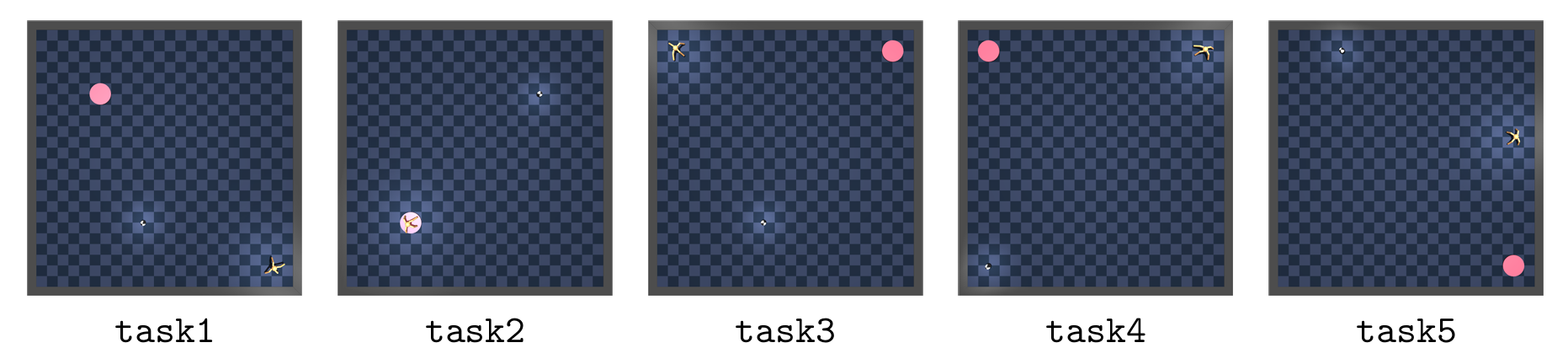} \\[2pt]
\textbf{AntSoccer-Medium}\\
\includegraphics[width=0.635\textwidth]{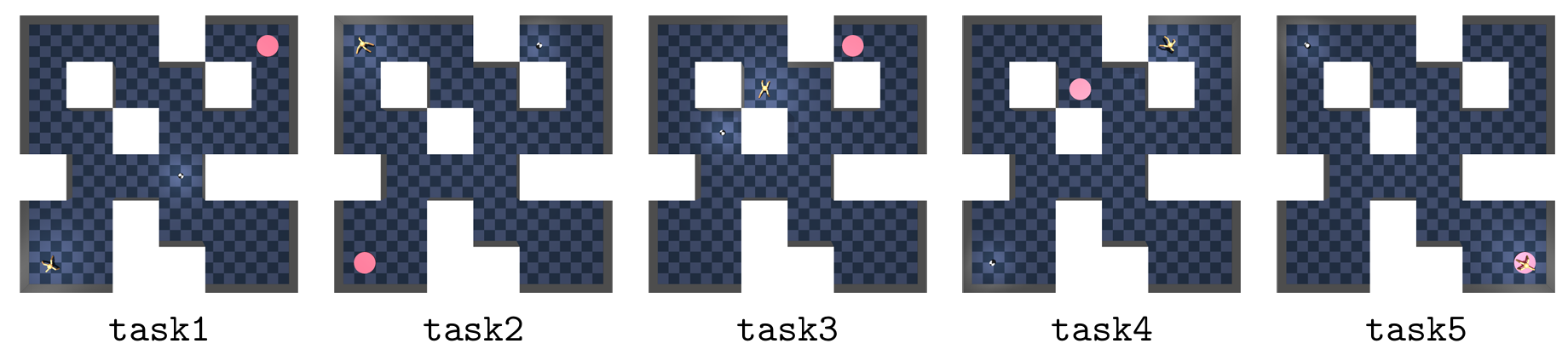}
\end{tabular}
\caption{Fixed evaluation goals used in the MangoBench locomotion
tasks. Each row is one environment, and the five columns
(\texttt{task1}--\texttt{task5}) are the predefined OGBench
start--goal configurations. Markers indicate the agent, target, and,
for AntSoccer, ball configuration.}
\label{fig:fixed-goal-environments}
\end{figure*}

All baselines follow the official MangoBench settings \cite{wang2026mangobench}. Our variants
retain the same HIQL-CTDE architecture and optimization protocol, but
the execution-grounding objectives differ.
Figure~\ref{fig:fixed-goal-environments} visualizes the 
goal configurations in each evaluation environment, while 
Table~\ref{tab:hyperparameters} summarizes the shared and
method-specific settings.

\begin{table}[!t]
\centering
\small
\setlength{\tabcolsep}{4pt}
\renewcommand{\arraystretch}{1.03}
\begin{tabular}{@{}
>{\raggedright\arraybackslash}p{0.41\columnwidth}
>{\raggedright\arraybackslash}p{0.29\columnwidth}
>{\raggedleft\arraybackslash}p{0.17\columnwidth}@{}}
\toprule
Hyperparameter & Setting & Value \\
\midrule
\multicolumn{3}{@{}l}{\textbf{Shared training and evaluation settings}} \\
\addlinespace[1pt]
Learning rate & All settings & $3\times10^{-4}$ \\
Optimizer & All settings & Adam \\
Gradient steps & All settings & $1{,}000{,}000$ \\
Batch size & All settings & $1024$ \\
Hidden dimension & All settings & $512$ \\
Hidden layers & Actor, value, and representation & $3$ \\
Target smoothing coefficient & All settings & $0.005$ \\
Evaluation episodes & Per goal and seed & $50$ \\
Agent factorization & Two agents & $2\times4$ \\
& Two agents (diagonal) & $2\times4d$ \\
& Four agents & $4\times2$ \\
Discount factor $\gamma$ & Giant & $0.995$ \\
& Other settings & $0.99$ \\
Actor-goal sampling $(p_{\rm random},p_{\rm traj})$ & Navigate & $(0,1)$ \\
& Stitch & $(0.5,0.5)$ \\
& Explore & $(1.0,0.0)$ \\
\addlinespace[2pt]
\multicolumn{3}{@{}l}{\textbf{Hierarchical and PGLS settings}} \\
\addlinespace[1pt]
Expectile & IHIQL/HIQL-CTDE/PGLS & $0.7$ \\
Temporal abstraction interval $k$ & Hierarchical methods & $25$ \\
Subgoal representation dimension & Hierarchical methods & $10$ \\
AWR coefficient & Explore & $10.0$ \\
& Other settings & $3.0$ \\
AWR weight clip $w_{\max}$ & All settings & $100$ \\
Reference loss coefficient $\lambda_{\rm ref}$ & PGLS & $1.0$ \\
Guidance coefficient $\lambda_{\rm PG}$ & PGLS & $1.0$ \\
\addlinespace[2pt]
\multicolumn{3}{@{}l}{\textbf{Flow-PGLS settings}} \\
\addlinespace[1pt]
Flow integration steps $K$ & Both flow variants & $4$ \\
Flow hidden dimension/layers & Flow modules & $512/3$ \\
Low-level FM coefficient $\lambda_\ell^{\rm FM}$ & Both flow variants & $1.0$ \\
Teacher-reg. coefficient $\lambda_{\rm TReg}$ & Flow-PGLS & $1.0$ \\
Raw-teacher FM coefficient $\lambda_{\rm raw}^{\rm FM}$ & Flow-PGLS & $1.0$ \\
Vector-field distillation coefficient $\lambda_{\rm VFD}$ & Flow-PGLS & $1.0$ \\
Flow action clipping & Both flow variants & $[-1,1]$ \\
\bottomrule
\end{tabular}
\caption{Shared and method-specific hyperparameters for the
MangoBench locomotion experiments. Unlisted settings follow the
official MangoBench configuration.}
\label{tab:hyperparameters}
\end{table}

\subsection{Datasets and Multi-Agent Construction}

MangoBench constructs its cooperative locomotion tasks from the
offline trajectories and goal-reaching environments released with
OGBench \cite{park2025ogbench,wang2026mangobench}. The conversion
partitions the original Ant action coordinates and the corresponding
observation coordinates among multiple agents while retaining the
underlying environment dynamics and team task. A global goal
$\mathbf g$ is an OGBench goal configuration, and agent $i$ receives
the projection $g_i$ onto the coordinates contained in its local
observation. The local goals therefore describe different views of
one shared task rather than independently sampled agent objectives.

\subsection{Goal Relabeling and Evaluation}

The released hierarchical sampler uses separate value, high-level
actor, and low-level actor goals. Value goals mix the current
observation, geometrically sampled future observations from the same
trajectory, and random dataset observations with probabilities
$(0.2,0.5,0.3)$. For high-level actor goals, the probabilities of a
random dataset goal and a uniformly sampled future trajectory goal
are $(0,1)$ for Navigate, $(0.5,0.5)$ for Stitch, and $(1,0)$ for
Explore. The low-level actor goal is the observation at
$\min(t+k,t_{\mathrm{end}})$. The high-level target is at
$\min(t+k,t_{\mathrm{goal}})$ for a future trajectory goal and at
$\min(t+k,t_{\mathrm{end}})$ for a random goal.

In the hierarchical training sampler, let $t_V$ denote the index of
the sampled value goal. The shared offline reward and bootstrap mask
are $r_t=\mathbf 1\{t=t_V\}-1$ and
$m_t=1-\mathbf 1\{t=t_V\}$. Evaluation uses the environment's success
criterion for each predefined goal.
Thus neither the reward nor the task objective is decomposed across
agents. Training may use joint observations and goals for centralized
evaluation, but the executed policy of agent $i$ receives only its
local observation and projected local goal.

Each OGBench environment task provides five predefined evaluation
goals, indexed as \texttt{task1}--\texttt{task5} by the MangoBench
evaluator. For every random seed, each method is evaluated for 50
episodes on each goal, giving 250 evaluation episodes per
experimental setting. We first average success across the five goals
and then report the mean and standard deviation over five seeds. All
methods use the same initial-state and success-checking protocol. No
evaluation trajectory is added to the offline training data, and all
reported policies execute without the centralized evaluator or the
training-only reference policy.

\subsection{Observation and Action Spaces}
\label{sec:observation-action-spaces}

We follow the locomotion factorization defined by MangoBench
\cite{wang2026mangobench}.  Consistent with the notation in the main
paper, the joint observation is denoted by
$\mathbf o^t=(o_1^t,\ldots,o_N^t)$, where $o_i^t$ is the local
observation of agent $i$.  AntMaze observations contain the Ant root pose and velocity
as shared components.  AntSoccer additionally shares the ball pose
and velocity.  Agent-specific components are the angles and angular
velocities of the hip and ankle joints controlled by that agent.
Goals are projected with the same observation masks.  Table
\ref{tab:local-observation-action-dimensions} gives the resulting
dimensions.

\begin{table}[!t]
\centering
\small
\setlength{\tabcolsep}{2pt}
\begin{tabular}{@{}llccccc@{}}
\toprule
Env. & Fact. & Agents &
\shortstack{Local\\obs.} & \shortstack{Local\\act.} &
\shortstack{Global\\obs.} & \shortstack{Joint\\act.} \\
\midrule
Maze
& $2\times4$  & 2 & 21 & 4 & 29 & 8 \\
& $2\times4d$ & 2 & 21 & 4 & 29 & 8 \\
& $4\times2$  & 4 & 17 & 2 & 29 & 8 \\
\midrule
Soccer
& $2\times4$  & 2 & 34 & 4 & 42 & 8 \\
& $2\times4d$ & 2 & 34 & 4 & 42 & 8 \\
& $4\times2$  & 4 & 30 & 2 & 42 & 8 \\
\bottomrule
\end{tabular}
\caption{Observation and action dimensions under each multi-agent
factorization. Local dimensions are reported per agent, and the joint
observation follows the definition
$\mathbf o^t=(o_1^t,\ldots,o_N^t)$ in the main paper. Maze and Soccer
denote AntMaze and AntSoccer.}
\label{tab:local-observation-action-dimensions}
\end{table}

\begin{table}[!t]
\centering
\small
\setlength{\tabcolsep}{3pt}
\begin{tabular}{@{}lll@{}}
\toprule
Factorization & Agent & Controlled legs \\
\midrule
$2\times4$
& Agent 0 & Legs 1 and 2 \\
& Agent 1 & Legs 3 and 4 \\
\midrule
$2\times4d$
& Agent 0 & Legs 1 and 4 \\
& Agent 1 & Legs 2 and 3 \\
\midrule
$4\times2$
& Agent $i$ & Leg $i+1$, $i\in\{0,1,2,3\}$ \\
\bottomrule
\end{tabular}
\caption{Ant actuator ownership under the three agent
factorizations. Each leg contributes one hip torque and one ankle
torque.}
\label{tab:ant-action-allocation}
\end{table}

The original Ant has eight continuous torque controls, one hip and
one ankle actuator for each of four legs.  The same action
factorization is used in AntMaze and AntSoccer.  As summarized in
Table~\ref{tab:ant-action-allocation}, $2\times4$ assigns adjacent
leg pairs, $2\times4d$ assigns diagonal leg pairs, and $4\times2$
assigns one complete leg to each agent.  The corresponding joint
angles and angular velocities follow the same ownership pattern in
the local observations.  At execution, each agent outputs only its
assigned torques; the environment action is reconstructed by placing
these local actions back into the original eight actuator
coordinates.

\subsection{PGLS Training Objective}
\label{sec:pgls-training-objective}

During PGLS training, a full minibatch is sampled once and then
partitioned into one local batch for each agent. Let $k$ denote the
temporal abstraction interval, i.e., the number of environment steps
between the current observation and the intended low-level hindsight
observation. For a transition at index $t$, let $t_{\mathrm{end}}$
denote the last valid time index of the offline trajectory containing
that transition. Throughout this supplement, $t+k$ denotes the
boundary-clipped index $\min\{t+k,t_{\mathrm{end}}\}$, and
$o_i^{t+k}$ is used as the low-level raw hindsight goal. The truncation at
$t_{\mathrm{end}}$ prevents hindsight selection from crossing the
trajectory boundary when fewer than $k$ steps remain. The
partitioning routine not only slices observations, goals, and actions
into their agent-local coordinates $o_i,a_i,g_i$, but also copies the
unsliced joint observations and goals into every local batch. Thus,
the centralized value path receives
$(\mathbf o^t,\mathbf o^{t+1},\mathbf g)$, whereas all three actor
paths receive only agent-local inputs.

\paragraph{Centralized value objective.}
The centralized evaluator contains two value heads
$V_{\omega_1}^{\mathrm{team}}$ and
$V_{\omega_2}^{\mathrm{team}}$, together with target parameters
$\bar\omega_1$ and $\bar\omega_2$. For each head $q\in\{1,2\}$,
define the temporal-difference residual
\begin{equation}
\delta_{q,t}(\mathbf g)
=
r_t(\mathbf o^t,\mathbf g)
+\gamma m_t
V_{\bar\omega_q}^{\mathrm{team}}
(\mathbf o^{t+1},\mathbf g)
-V_{\omega_q}^{\mathrm{team}}
(\mathbf o^t,\mathbf g),
\label{eq:app-team-td}
\end{equation}
where $m_t$ is the relabeled bootstrap mask. The centralized update
sums the weighted squared residuals of the two heads, with a shared
expectile weight and $\tau_{\mathrm{exp}}=0.7$:
\begin{equation}
\mathcal L_V^{\mathrm{team}}
=\mathbb E_{\mathcal D}\!\left[
\left|\tau_{\mathrm{exp}}-\mathbf 1\{e_t<0\}\right|
\sum_{q=1}^{2}\delta_{q,t}(\mathbf g)^2
\right].
\label{eq:app-team-value-loss}
\end{equation}
The weight uses the sign of the residual computed from the minimum
next-state target value and the mean current-state target value:
\begin{equation}
\begin{aligned}
e_t(\mathbf g)
={}&r_t+\gamma m_t\min_{q\in\{1,2\}}
 V_{\bar\omega_q}^{\mathrm{team}}(\mathbf o^{t+1},\mathbf g)\\
&-\tfrac12\sum_{q=1}^{2}
 V_{\bar\omega_q}^{\mathrm{team}}(\mathbf o^t,\mathbf g).
\end{aligned}
\label{eq:app-expectile-loss}
\end{equation}
The target parameters are updated by Polyak averaging after each
optimization step. Here, $\bar\omega_q$ denotes the target parameters,
whereas $\bar V$ denotes the mean of the two online value heads and
$\bar A_t^\ell$ is the advantage computed from this mean.

\paragraph{Weighting and policy parameterization.}
For policy extraction, we use the mean of the two online value heads,
\begin{equation}
\bar V(\mathbf o,\mathbf g)
=\frac{1}{2}
\sum_{q=1}^{2}
V_{\omega_q}^{\mathrm{team}}(\mathbf o,\mathbf g)
\label{eq:value_mean}
\end{equation}
defines
\[
\begin{aligned}
\bar A_t^\ell
&=\bar V(\mathbf o^{t+1},\mathbf o^{t+k})
-\bar V(\mathbf o^t,\mathbf o^{t+k}),\\
\bar w_t^\ell
&=\operatorname{sg}\!\left[
\min\{\exp(\beta_\ell\bar A_t^\ell),w_{\max}\}\right],
\qquad w_{\max}=100.
\end{aligned}
\]
The same stopped weight is used in the low-level actor loss,
raw-context reference loss, and reference-matching loss.  The high-level weight is
constructed analogously from the joint high-level target and goal.
All Gaussian actors use a state-independent unit-diagonal covariance
matrix
during training. 
Specifically, for a conditioning input $x_i$, each actor is
parameterized as
\[
\begin{aligned}
\pi_i(a_i\mid x_i)
&=\mathcal N\!\left(a_i;\mu_i(x_i),I\right),\\
\mu_i(x_i)
&=\mathbb E_{a_i\sim\pi_i(\cdot\mid x_i)}[a_i].
\end{aligned}
\]
Thus, $\mu_i(x_i)$ is the conditional action mean predicted by the
actor. We denote the low-level and reference means by $\mu_i^\ell$
and $\mu_i^{\mathrm{ref}}$, respectively.
\paragraph{Joint training objective.}
For each agent, one update minimizes
\begin{equation}
\begin{aligned}
\mathcal L_i^{\mathrm{PGLS}}
={}&\mathcal L_{V}^{\mathrm{team}}
+\mathcal L_{h,i}
+\mathcal L_{\ell,i}\\
&+\lambda_{\mathrm{ref}}\mathcal L_{\mathrm{ref},i}
+\lambda_{\mathrm{PG}}\mathcal L_{\mathrm{PG},i}.
\end{aligned}
\label{eq:pgls-joint-loss}
\end{equation}
We use
$\lambda_{\mathrm{ref}}=\lambda_{\mathrm{PG}}=1$.
The reference policy is fitted to the dataset action using the same
stopped team-aware weight as the low-level actor:
\begin{equation}
\mathcal L_{\mathrm{ref},i}
=-
\mathbb E_{\mathcal D}
\left[
\bar w_t^\ell
\log\pi_i^{\mathrm{ref}}
\left(a_i^t\mid o_i^t,o_i^{t+k}\right)
\right].
\label{eq:app-reference-loss}
\end{equation}
The resulting conditional action mean is treated as a fixed target
in the guidance loss:
\begin{equation}
\begin{aligned}
\mathcal L_{\mathrm{PG},i}
=\mathbb E_{\mathcal D}\Bigl[
\bar w_t^\ell
\bigl\|
&\mu_i^\ell(o_i^t,z_i^{t+k})\\[-2pt]
&-\operatorname{sg}[\mu_i^{\mathrm{ref}}
(o_i^t,o_i^{t+k})]
\bigr\|_2^2
\Bigr].
\end{aligned}
\label{eq:app-policy-guidance-loss}
\end{equation}
Because both actors have unit diagonal covariance,
Eq.~\eqref{eq:app-reference-loss} is a weighted squared action error
up to an additive constant and a fixed factor of $1/2$.
Equation~\eqref{eq:app-policy-guidance-loss} is the corresponding
implemented mean-matching loss; its reference output is stopped, but
gradients propagate through $\mu_i^\ell$ and
$z_i^{t+k}=\phi_i^{\mathrm{loc}}(o_i^t,o_i^{t+k})$.
All five terms are evaluated at the same pre-update parameters and
applied in one Adam update; the target value parameters are then
Polyak averaged. In PGLS, the local representation is stopped in
$\mathcal L_{\ell,i}$ and remains differentiable in
$\mathcal L_{\mathrm{PG},i}$, so the encoder is shaped by the
raw-context conditional-mean target rather than by each individual
dataset action. PGLS-Direct instead sets
$\lambda_{\mathrm{ref}}=\lambda_{\mathrm{PG}}=0$ and retains the
gradient from $\mathcal L_{\ell,i}$ to the local encoder. HIQL-CTDE
also stops this gradient but has no reference-guidance objective.

\begin{algorithm}[t]
\caption{One joint optimization step for Gaussian PGLS}
\label{alg:pgls-training}
\begin{algorithmic}[1]
\REQUIRE Offline dataset $\mathcal D$, abstraction interval $k$,
agent count $N$, weight clip $w_{\max}=100$
\STATE Sample one full batch $\mathcal B$ and construct hindsight
goals with episode-boundary clipping.
\STATE Partition $\mathcal B$ into local batches
$\{\mathcal B_i\}_{i=1}^N$ while retaining joint CTDE fields.
\FOR{$i=1,\ldots,N$}
    \STATE Compute the twin expectile value loss
    $\mathcal L_{V}^{\mathrm{team}}$ from joint fields.
    \STATE Compute stopped and clipped weights
    $\bar w_t^h,\bar w_t^\ell$ from the mean twin value.
    \STATE Encode
    $z_i=\phi_i^{\mathrm{loc}}(o_i^t,o_i^{t+k})$.
    \STATE Stop the encoded high-level target supplied by
    $\mathcal B_i$ and compute $\mathcal L_{h,i}$.
    \STATE Compute $\mathcal L_{\ell,i}$ from
    $\pi_i^\ell(a_i^t\mid o_i^t,\operatorname{sg}[z_i])$.
    \STATE Fit the raw-context reference with
    $\mathcal L_{\mathrm{ref},i}
    =-\mathbb E[\bar w_t^\ell
    \log\pi_i^{\mathrm{ref}}(a_i^t\mid o_i^t,o_i^{t+k})]$.
    \STATE Set the stopped reference mean
    $\bar\mu_i^{\mathrm{ref}}
    =\operatorname{sg}[
    \mu_i^{\mathrm{ref}}(o_i^t,o_i^{t+k})]$.
    \STATE Compute
    $\mathcal L_{\mathrm{PG},i}
    =\mathbb E[\bar w_t^\ell
    \|\mu_i^\ell(o_i^t,z_i)
    -\bar\mu_i^{\mathrm{ref}}\|_2^2]$.
    \STATE Apply one Adam step to
    $\mathcal L_i^{\mathrm{PGLS}}$ in
    Eq.~\eqref{eq:pgls-joint-loss}.
    \STATE Soft-update the target value parameters with coefficient
    $\tau$.
\ENDFOR
\end{algorithmic}
\end{algorithm}

\paragraph{Decentralized execution.}
The reference and centralized value modules are not called at test
time.  Agent $i$ samples a latent subgoal from
$\pi_i^h(\cdot\mid o_i^t,g_i)$, normalizes it to Euclidean length
$\sqrt{d_z}$, and passes it to
$\pi_i^\ell(\cdot\mid o_i^t,z_i)$.  Continuous actions are finally
clipped componentwise to $[-1,1]$.  This is the same execution path
for HIQL-CTDE, PGLS-Direct, and PGLS.

\subsection{Flow-PGLS Training Objective}
\label{sec:flow-pgls-training-objective}

The two conditional-flow variants, Flow-PGLS-Direct and Flow-PGLS,
replace only the continuous low-level policy with a
\emph{latent-subgoal-conditioned action flow}. The
high-level actor remains the Gaussian policy
$\pi_i^h(z_i\mid o_i^t,g_i)$ used above; its sampled output is
normalized to Euclidean length $\sqrt{d_z}$.  The resulting latent
subgoal conditions an action-space vector field
\begin{equation}
v_{\theta_i}^{\ell}
\left(a,u,o_i^t,z_i\right),
\qquad
z_i=\phi_i^{\mathrm{loc}}(o_i^t,o_i^{t+k}),
\end{equation}
where $u\in[0,1]$ is the continuous flow-time variable. During
training, $u\sim\mathcal U(0,1)$ indexes a point on the interpolation
from a Gaussian noise action at $u=0$ to a dataset action at $u=1$;
during generation, the vector field is evaluated at the discrete
Euler times $u_j=j/K$. 
Thus, the flow state is the action $a$, while the latent subgoal
$z_i$ is a conditioning variable.

\paragraph{Direct variant: Advantage-weighted action flow matching.}
Flow-PGLS-Direct trains no raw-goal teacher and instead directly
backpropagates the low-level flow-matching loss through the local
representation.
For each dataset action $a_i^t$, we independently sample
\begin{equation}
a_i^0\sim\mathcal N(0,I),
\qquad
u\sim\mathcal U(0,1),
\end{equation}
and construct the straight interpolation path and its target
velocity as
\begin{equation}
a_i^u=(1-u)a_i^0+u a_i^t,
\qquad
\dot a_i^u=a_i^t-a_i^0.
\label{eq:flow-bridge}
\end{equation}
Using the same stopped, clipped centralized-advantage weight
$\bar w_t^\ell$ as the Gaussian low-level actor, the
latent-conditioned field is trained by
\begin{equation}
\mathcal L_{\mathrm{FM},i}^{\ell}
=
\mathbb E\left[
\bar w_t^\ell
\left\|
v_{\theta_i}^{\ell}
\left(a_i^u,u,o_i^t,z_i\right)
-\dot a_i^u
\right\|_2^2
\right].
\label{eq:low-flow-matching}
\end{equation}
The squared error is summed over action coordinates before averaging
over the minibatch. The weight is
\[
\bar w_t^\ell
=
\operatorname{sg}\!\left[
\min\left\{
\exp\!\left(\beta_\ell\bar A_t^\ell\right),w_{\max}
\right\}
\right],
\]
where $w_{\max}=100$, and the default \texttt{central} setting computes
$\bar A_t^\ell$ from the mean of the twin centralized value heads,
as specified in Eq.~\eqref{eq:value_mean}.
Hence,
\begin{equation}
\nabla_{\phi_i^{\mathrm{loc}}}
\mathcal L_{\mathrm{FM},i}^{\ell}
=
\frac{\partial\mathcal L_{\mathrm{FM},i}^{\ell}}
{\partial z_i}
\frac{\partial z_i}
{\partial\phi_i^{\mathrm{loc}}}.
\label{eq:flow-direct-repgrad}
\end{equation}
No stop-gradient is applied to $z_i$ on this path.
Its complete training objective is
\begin{equation}
\mathcal L_i^{\mathrm{Flow\text{-}PGLS\text{-}Direct}}
=
\mathcal L_{V}^{\mathrm{team}}
+\mathcal L_{h,i}
+\lambda_{\ell}^{\mathrm{FM}}
\mathcal L_{\mathrm{FM},i}^{\ell}.
\label{eq:flow-direct-loss}
\end{equation}
We use $\lambda_{\ell}^{\mathrm{FM}}=1$.

\paragraph{Flow-PGLS: Raw-goal teacher and vector-field
distillation.}
Flow-PGLS retains the student flow-matching loss and adds a raw-goal
flow teacher and vector-field distillation.
It instantiates a training-only reference field
conditioned directly on the raw local hindsight goal,
\[
v_{\eta_i}^{\mathrm{raw}}
\left(a_i^u,u,o_i^t,o_i^{t+k}\right).
\]
It is fitted using the same bridge construction, target velocity, and
advantage weighting as the student:
\begin{equation}
\mathcal L_{\mathrm{FM},i}^{\mathrm{raw}}
=
\mathbb E\left[
\bar w_t^\ell
\left\|
v_{\eta_i}^{\mathrm{raw}}
\left(a_i^u,u,o_i^t,o_i^{t+k}\right)
-\dot a_i^u
\right\|_2^2
\right].
\label{eq:raw-flow-matching}
\end{equation}
At the identical $(a_i^u,u)$ bridge point, the teacher field is
distilled into the latent-conditioned student:
\begin{equation}
\begin{aligned}
\mathcal L_{\mathrm{VFD},i}
=
\mathbb E\Big[
\bar w_t^\ell
\big\|
&v_{\theta_i}^{\ell}
\left(a_i^u,u,o_i^t,z_i\right)\\
&-\operatorname{sg}\!\left[
v_{\eta_i}^{\mathrm{raw}}
\left(a_i^u,u,o_i^t,o_i^{t+k}\right)
\right]
\big\|_2^2
\Big].
\end{aligned}
\label{eq:vector-field-distillation}
\end{equation}
The stop-gradient in
Eq.~\eqref{eq:vector-field-distillation} ensures that
this term updates the student field and local representation, but
not the teacher field. The
teacher remains trainable through
$\mathcal L_{\mathrm{FM},i}^{\mathrm{raw}}$.

\paragraph{Flow-PGLS objective and gradient routing.}
The exact Flow-PGLS objective is
\begin{equation}
\begin{aligned}
\mathcal L_i^{\mathrm{Flow\text{-}PGLS}}
={}&
\mathcal L_{V}^{\mathrm{team}}
+\mathcal L_{h,i}\\
&+\lambda_{\ell}^{\mathrm{FM}}\mathcal L_{\mathrm{FM},i}^{\ell}\\
&+\lambda_{\mathrm{TReg}}
\left(
\lambda_{\mathrm{raw}}^{\mathrm{FM}}
\mathcal L_{\mathrm{FM},i}^{\mathrm{raw}}
+\lambda_{\mathrm{VFD}}
\mathcal L_{\mathrm{VFD},i}
\right).
\end{aligned}
\label{eq:flow-pgls-loss}
\end{equation}
We use
$\lambda_{\ell}^{\mathrm{FM}}
=\lambda_{\mathrm{TReg}}
=\lambda_{\mathrm{raw}}^{\mathrm{FM}}
=\lambda_{\mathrm{VFD}}=1$.
Both $\mathcal L_{\mathrm{FM},i}^{\ell}$ and
$\mathcal L_{\mathrm{VFD},i}$ update the student field and local
encoder. The teacher output is stopped inside the VFD term, and the
teacher is trained through $\mathcal L_{\mathrm{FM},i}^{\mathrm{raw}}$.
Teacher flow matching and VFD share a bridge sample; the direct
student loss uses an independent bridge draw.

\paragraph{Euler action generation.}
At decentralized execution time, the raw-goal teacher and all
centralized value modules are discarded.  After sampling and
normalizing $z_i$ with the high-level actor, the low-level policy
draws $a_i^{(0)}\sim\mathcal N(0,I)$ and applies
\begin{equation}
\begin{aligned}
a_i^{(j+1)}
&=
a_i^{(j)}
+\frac{1}{K}
v_{\theta_i}^{\ell}
\left(
a_i^{(j)},\frac{j}{K},o_i^t,z_i
\right),\\
&\hspace{7em}j=0,\ldots,K-1.
\end{aligned}
\label{eq:flow-euler}
\end{equation}
We use $K=4$ Euler steps and clip the final action
componentwise to $[-1,1]$.  The temperature argument affects the
Gaussian high-level actor but is not applied to the low-level flow
integration.

\begin{table}[!t]
\centering
\small
\setlength{\tabcolsep}{4pt}
\renewcommand{\arraystretch}{1.03}
\begin{tabular}{@{}
>{\raggedright\arraybackslash}p{0.41\columnwidth}
>{\raggedright\arraybackslash}p{0.32\columnwidth}
>{\raggedleft\arraybackslash}p{0.14\columnwidth}@{}}
\toprule
Hyperparameter & Setting & Value \\
\midrule
ICRL latent dimension & All settings & $512$ \\
ICRL policy coefficient & Navigate/Stitch & $0.1$ \\
& Explore & $0.003$ \\
& AntSoccer & $0.3$ \\
GCOMIGA mixing hidden dimension & All settings & $128$ \\
GCOMIGA AWR coefficient & All settings & $10.0$ \\
GCOMAR rectification iterations & All settings & $2$ \\
GCOMAR rectification samples & All settings & $20$ \\
GCOMAR rectification elites & All settings & $5$ \\
GCOMAR actor coefficient & Navigate & $0.5$ \\
& Stitch & $0.7$ \\
& Explore/AntSoccer & $1.0$ \\
GCOMAR CQL coefficient & Navigate/AntSoccer & $5.0$ \\
& Stitch/Explore & $1.0$ \\
\bottomrule
\end{tabular}
\caption{Baseline-specific hyperparameters for the reported
MangoBench comparisons. GCOMIGA and GCOMAR settings describe the
benchmark baselines, separately from the release launcher variants.}
\label{tab:baseline-hyperparameters}
\end{table}

\subsection{Baseline Details}

The reported comparisons use the MangoBench datasets and evaluation
protocol. Below we describe the released learner where it matches the
reported method, and identify the GCOMIGA- and GCOMAR-style launcher
options separately from the corresponding MangoBench baselines.

\paragraph{GCMBC.}
Goal-Conditioned Multi-Agent Behavior Cloning is the fully
decentralized extension of GCBC used by MangoBench
\cite{ghosh2021learning,wang2026mangobench}. Each agent predicts its
dataset action from a local observation and a relabeled actor goal:
\[
\max_{\pi_i}\;
\mathbb E_{\substack{(o_i^t,a_i^t)\sim\mathcal D\\
g_i\sim p_{\mathrm{actor}}(\cdot\mid\tau)}}
\left[
\log\pi_i(a_i^t\mid o_i^t,g_i)
\right].
\]
The method neither learns a value function nor uses centralized
information, and therefore measures the goal-reaching behavior that
can be recovered by direct supervised learning.

\paragraph{ICRL.}
Independent Contrastive Reinforcement Learning trains a contrastive
goal-conditioned critic separately for each agent
\cite{eysenbach2022contrastive,wang2026mangobench}. The diagonal
pairs in a minibatch use the sampled value goals as positives; the
off-diagonal pairs use other goals from that minibatch as negatives.
The contrastive objective is
\[
\begin{aligned}
\max_{f_i}\quad
\mathbb E\bigl[
&\log\sigma\!\left(f_i(o_i^t,a_i^t,g_i^+)\right)\\
&+\log\!\left(1-\sigma\!\left(
f_i(o_i^t,a_i^t,g_i^-)
\right)\right)
\bigr],
\end{aligned}
\]
where
\[
f_i(o_i,a_i,g_i)
=
\frac{\varphi_i(o_i,a_i)^\top\psi_i(g_i)}{\sqrt d}.
\]
For the locomotion experiments, we follow the released MangoBench
configuration and use its behavior-constrained deterministic
policy-extraction objective; the coefficients reported in
Table~\ref{tab:baseline-hyperparameters} are the corresponding DDPG+BC
coefficients. All critics and policies remain local, so ICRL uses
fully decentralized training and execution.

\paragraph{IHIQL.}
Independent HIQL applies the hierarchical HIQL construction to every
agent using only local observations and goals
\cite{park2023hiql,wang2026mangobench}. Each agent uses the twin-head
update with local observations and goals:
\begin{equation}
\mathcal L_{V,i}^{\mathrm{IHIQL}}
=\mathbb E_{\mathcal D}\!\left[
\left|\tau_{\mathrm{exp}}-\mathbf 1\{e_{i,t}<0\}\right|
\sum_{q=1}^{2}\delta_{i,q,t}^2
\right],
\label{eq:ihiql-local-value-loss}
\end{equation}
where $e_{i,t}$ and $\delta_{i,q,t}$ are the local counterparts of
Eqs.~\eqref{eq:app-expectile-loss} and \eqref{eq:app-team-td}.
The method extracts its high- and low-level policies through
advantage-weighted regression:
\[
\begin{aligned}
\max_{\pi_i^h}\;
\mathbb E
\left[
\exp\!\left(\beta A_i^h\right)
\log\pi_i^h(z_i^{t+k}\mid o_i^t,g_i)
\right],
\\
\max_{\pi_i^\ell}\;
\mathbb E
\left[
\exp\!\left(\beta A_i^\ell\right)
\log\pi_i^\ell(a_i^t\mid o_i^t,z_i^{t+k})
\right].
\end{aligned}
\]
Both policies use clipped, stopped weights derived from local value
differences. IHIQL uses independent value learning and decentralized
execution.

\paragraph{HIQL-CTDE.}
HIQL-CTDE \cite{wang2026mangobench} retains the two-level HIQL policy architecture but replaces
the independent value learners with an action-free centralized team
value. It trains this evaluator using the twin-head expectile objective
in Eq.~\eqref{eq:app-team-value-loss}. Differences of the mean value
in Eq.~\eqref{eq:value_mean} define the shared high- and low-level
advantage weights used to train decentralized policies. The evaluator
observes joint observations and goals only during training; each agent
uses the high-level policy to infer the latent from $(o_i^t,g_i)$
at execution. The randomly initialized actor-side encoder is separate
from the centralized value encoder, and both actor losses stop its
gradient. No auxiliary objective updates it in this baseline.

\paragraph{GCOMIGA and GCOMAR.}
The benchmark columns use MangoBench's goal-conditioned OMIGA and
OMAR baselines \cite{wang2023offline,pan2022plan,wang2026mangobench}.
The release launcher provides GCOMIGA- and GCOMAR-style implementations
on top of independent CRL. The former fits local contrastive critics
and values and uses clipped advantage-weighted behavior cloning.
The latter fits local contrastive critics and uses a DDPG-style actor
loss with normalized critic values and behavior cloning. The launcher
variants omit the benchmark-specific mixing and action rectification
modules, respectively. Table~\ref{tab:baseline-hyperparameters} lists
the settings for the reported MangoBench baselines.

\section{Additional Experimental Results}

Table~\ref{tab:antmaze_final} provides the complete AntMaze
results, combining the controlled baselines with HIQL-CTDE,
PGLS-Direct, and PGLS. Table~\ref{tab:complete_antsoccer_results}
reports the corresponding AntSoccer Navigate and Stitch results,
combining the controlled baselines with HIQL-CTDE and the two
conditional-flow variants.

\paragraph{Complete AntMaze results.}
Across all 33 AntMaze settings, PGLS achieves the highest mean success rate in 18
settings. Its gains over PGLS-Direct are concentrated in Navigate and
Stitch, where it outperforms PGLS-Direct in 9 of 12 and 11 of
12 settings, respectively. The difference is clearest on the Giant
layouts. Across the three Navigate factorizations, reference
guidance raises success from $44.6\%$, $42.0\%$, and $29.6\%$ to
$62.2\%$, $65.2\%$, and $43.0\%$; on Giant-Stitch, the corresponding
changes are from $4.2\%$, $3.1\%$, and $2.0\%$ to $21.8\%$,
$19.8\%$, and $8.7\%$. This pattern does not extend uniformly to Explore tasks, where
the Direct variant retains a clear advantage on the Teleport layouts.
These results indicate that reference guidance is most beneficial in
long-horizon and compositional tasks.

\paragraph{Complete AntSoccer results.}
One of the two flow variants achieves the highest mean success rate in 11 of the 12
AntSoccer settings, demonstrating the consistent benefit of a more
expressive low-level policy. Flow-PGLS improves over
Flow-PGLS-Direct in six settings and trails it in six. Its gains are
more visible on the Arena layouts and in Stitch tasks, whereas
Flow-PGLS-Direct is stronger throughout Medium-Navigate. The two variants are
therefore competitive overall, and their small differences should be
interpreted together with their standard deviations rather than as a
strict ordering. The full table supports the benefit of
conditional-flow policy modeling, while the additional contribution
of vector-field distillation remains dependent on the task and agent
factorization.

\additionalresulttables
\FloatBarrier

\begin{table*}[!t]
\centering
\small
\setlength{\tabcolsep}{1.2pt}
\begin{tabular}{@{}lllcccccccc@{}}
\toprule
Task & Maze & Agents & IHIQL & ICRL & GCMBC & GCOMIGA & GCOMAR & \shortstack{HIQL-\\CTDE} & \shortstack{PGLS-\\Direct} & PGLS \\
\midrule
\multirow{12}{*}{Navigate} & \multirow{3}{*}{Medium} & 2x4 & $94.6 \pm 1.3$ & $93.2 \pm 2.1$ & $24.7 \pm 3.0$ & $6.1 \pm 0.9$ & $6.8 \pm 0.7$ & $87.0 \pm 2.4$ & $\mathbf{95.8 \pm 0.6}$ & $95.3 \pm 2.5$ \\
 &  & 2x4d & $94.0 \pm 2.2$ & $95.7 \pm 2.2$ & $27.4 \pm 2.4$ & $8.4 \pm 2.6$ & $5.6 \pm 1.3$ & $86.6 \pm 2.5$ & $96.5 \pm 0.8$ & $\mathbf{98.5 \pm 0.5}$ \\
 &  & 4x2 & $94.7 \pm 0.8$ & $91.5 \pm 0.7$ & $10.9 \pm 1.5$ & $6.4 \pm 1.5$ & $8.7 \pm 1.3$ & $89.9 \pm 1.5$ & $94.8 \pm 0.6$ & $\mathbf{96.9 \pm 0.8}$ \\
\cmidrule(lr){2-11}
 & \multirow{3}{*}{Large} & 2x4 & $87.7 \pm 1.9$ & $82.8 \pm 3.7$ & $16.5 \pm 2.6$ & $2.3 \pm 0.5$ & $2.4 \pm 0.3$ & $51.7 \pm 5.0$ & $86.2 \pm 1.2$ & $\mathbf{89.3 \pm 2.9}$ \\
 &  & 2x4d & $89.9 \pm 3.6$ & $83.8 \pm 10.8$ & $18.3 \pm 4.6$ & $2.1 \pm 0.5$ & $7.2 \pm 1.5$ & $57.4 \pm 3.9$ & $86.7 \pm 1.1$ & $\mathbf{92.3 \pm 2.0}$ \\
 &  & 4x2 & $87.1 \pm 1.9$ & $72.2 \pm 5.8$ & $3.3 \pm 1.6$ & $2.0 \pm 0.0$ & $2.6 \pm 0.8$ & $48.8 \pm 4.5$ & $81.4 \pm 2.0$ & $\mathbf{88.0 \pm 1.5}$ \\
\cmidrule(lr){2-11}
 & \multirow{3}{*}{Giant} & 2x4 & $52.3 \pm 4.6$ & $15.9 \pm 2.9$ & $0.0 \pm 0.0$ & $0.0 \pm 0.0$ & $0.0 \pm 0.0$ & $2.3 \pm 1.2$ & $44.6 \pm 3.0$ & $\mathbf{62.2 \pm 2.7}$ \\
 &  & 2x4d & $53.8 \pm 2.6$ & $13.7 \pm 5.8$ & $0.0 \pm 0.0$ & $0.0 \pm 0.0$ & $0.3 \pm 0.2$ & $2.1 \pm 0.9$ & $42.0 \pm 5.0$ & $\mathbf{65.2 \pm 2.8}$ \\
 &  & 4x2 & $33.1 \pm 4.6$ & $6.1 \pm 1.9$ & $0.0 \pm 0.0$ & $0.0 \pm 0.0$ & $0.3 \pm 0.2$ & $0.3 \pm 0.3$ & $29.6 \pm 4.5$ & $\mathbf{43.0 \pm 1.3}$ \\
\cmidrule(lr){2-11}
 & \multirow{3}{*}{Teleport} & 2x4 & $47.1 \pm 1.6$ & $\mathbf{50.6 \pm 2.1}$ & $24.8 \pm 3.1$ & $10.3 \pm 2.0$ & $6.2 \pm 1.1$ & $20.6 \pm 6.2$ & $46.2 \pm 2.8$ & $43.6 \pm 2.7$ \\
 &  & 2x4d & $47.5 \pm 2.6$ & $\mathbf{51.9 \pm 1.3}$ & $27.2 \pm 4.6$ & $11.2 \pm 3.4$ & $5.5 \pm 1.5$ & $27.0 \pm 9.4$ & $51.0 \pm 3.0$ & $51.0 \pm 2.5$ \\
 &  & 4x2 & $48.8 \pm 2.2$ & $45.6 \pm 2.1$ & $15.4 \pm 0.9$ & $15.4 \pm 3.6$ & $3.2 \pm 0.3$ & $27.9 \pm 5.3$ & $51.4 \pm 1.2$ & $\mathbf{52.0 \pm 1.6}$ \\
\midrule
\multirow{12}{*}{Stitch} & \multirow{3}{*}{Medium} & 2x4 & $\mathbf{94.1 \pm 1.5}$ & $65.2 \pm 3.6$ & $44.1 \pm 1.5$ & $3.7 \pm 1.0$ & $19.6 \pm 1.2$ & $31.1 \pm 7.9$ & $93.0 \pm 2.2$ & $93.6 \pm 1.3$ \\
 &  & 2x4d & $94.5 \pm 2.7$ & $63.1 \pm 5.0$ & $49.2 \pm 1.4$ & $4.6 \pm 1.1$ & $10.8 \pm 3.8$ & $30.0 \pm 8.7$ & $93.4 \pm 1.4$ & $\mathbf{94.8 \pm 1.2}$ \\
 &  & 4x2 & $\mathbf{93.7 \pm 1.2}$ & $61.3 \pm 4.4$ & $44.4 \pm 1.5$ & $7.7 \pm 3.6$ & $18.8 \pm 2.7$ & $29.0 \pm 3.0$ & $89.4 \pm 2.4$ & $92.1 \pm 1.7$ \\
\cmidrule(lr){2-11}
 & \multirow{3}{*}{Large} & 2x4 & $\mathbf{79.8 \pm 2.0}$ & $8.9 \pm 1.7$ & $0.8 \pm 0.6$ & $0.4 \pm 0.4$ & $5.2 \pm 2.5$ & $13.5 \pm 3.5$ & $61.0 \pm 4.0$ & $76.0 \pm 6.6$ \\
 &  & 2x4d & $\mathbf{75.0 \pm 3.3}$ & $7.4 \pm 1.3$ & $10.5 \pm 2.2$ & $2.9 \pm 0.9$ & $9.2 \pm 2.8$ & $13.3 \pm 4.9$ & $58.8 \pm 7.9$ & $72.9 \pm 5.1$ \\
 &  & 4x2 & $64.9 \pm 2.7$ & $6.5 \pm 1.5$ & $0.0 \pm 0.0$ & $0.7 \pm 0.5$ & $2.8 \pm 1.5$ & $7.6 \pm 3.1$ & $53.8 \pm 4.9$ & $\mathbf{68.4 \pm 2.8}$ \\
\cmidrule(lr){2-11}
 & \multirow{3}{*}{Giant} & 2x4 & $5.3 \pm 3.4$ & $0.0 \pm 0.0$ & $0.0 \pm 0.0$ & $0.0 \pm 0.0$ & $0.0 \pm 0.0$ & $0.0 \pm 0.0$ & $4.2 \pm 1.0$ & $\mathbf{21.8 \pm 5.0}$ \\
 &  & 2x4d & $0.8 \pm 0.7$ & $0.0 \pm 0.0$ & $0.0 \pm 0.0$ & $0.0 \pm 0.0$ & $0.0 \pm 0.0$ & $0.0 \pm 0.0$ & $3.1 \pm 1.8$ & $\mathbf{19.8 \pm 6.9}$ \\
 &  & 4x2 & $0.3 \pm 0.2$ & $0.0 \pm 0.0$ & $0.0 \pm 0.0$ & $0.0 \pm 0.0$ & $0.0 \pm 0.0$ & $0.0 \pm 0.0$ & $2.0 \pm 1.2$ & $\mathbf{8.7 \pm 3.4}$ \\
\cmidrule(lr){2-11}
 & \multirow{3}{*}{Teleport} & 2x4 & $\mathbf{38.1 \pm 1.7}$ & $33.1 \pm 2.4$ & $26.4 \pm 3.7$ & $10.9 \pm 2.1$ & $5.9 \pm 2.8$ & $19.7 \pm 2.0$ & $32.6 \pm 3.9$ & $33.8 \pm 2.7$ \\
 &  & 2x4d & $\mathbf{39.6 \pm 1.6}$ & $30.6 \pm 3.1$ & $32.8 \pm 1.6$ & $3.5 \pm 0.5$ & $3.6 \pm 1.4$ & $16.6 \pm 5.2$ & $32.6 \pm 4.1$ & $34.9 \pm 4.4$ \\
 &  & 4x2 & $\mathbf{36.7 \pm 2.9}$ & $30.1 \pm 2.7$ & $23.3 \pm 0.8$ & $7.5 \pm 0.7$ & $11.7 \pm 5.6$ & $13.8 \pm 2.6$ & $34.9 \pm 1.4$ & $34.6 \pm 4.5$ \\
\midrule
\multirow{9}{*}{Explore} & \multirow{3}{*}{Medium} & 2x4 & $34.0 \pm 6.5$ & $1.4 \pm 0.5$ & $1.5 \pm 0.6$ & $2.0 \pm 0.8$ & $0.0 \pm 0.0$ & $14.9 \pm 9.0$ & $\mathbf{44.6 \pm 7.6}$ & $\mathbf{44.6 \pm 10.4}$ \\
 &  & 2x4d & $37.4 \pm 9.5$ & $2.3 \pm 0.9$ & $3.2 \pm 0.7$ & $2.7 \pm 0.8$ & $0.0 \pm 0.0$ & $9.9 \pm 5.9$ & $42.2 \pm 4.8$ & $\mathbf{49.0 \pm 5.0}$ \\
 &  & 4x2 & $24.9 \pm 4.1$ & $0.1 \pm 0.2$ & $0.1 \pm 0.2$ & $2.1 \pm 0.4$ & $0.0 \pm 0.0$ & $7.1 \pm 2.9$ & $\mathbf{45.0 \pm 3.5}$ & $37.7 \pm 9.2$ \\
\cmidrule(lr){2-11}
 & \multirow{3}{*}{Large} & 2x4 & $5.7 \pm 2.0$ & $0.0 \pm 0.0$ & $0.0 \pm 0.0$ & $0.5 \pm 0.2$ & $0.0 \pm 0.0$ & $1.0 \pm 1.0$ & $6.3 \pm 2.2$ & $\mathbf{9.6 \pm 5.4}$ \\
 &  & 2x4d & $1.2 \pm 1.3$ & $0.0 \pm 0.0$ & $0.0 \pm 0.0$ & $1.4 \pm 1.3$ & $0.0 \pm 0.0$ & $1.4 \pm 1.7$ & $4.1 \pm 1.8$ & $\mathbf{10.6 \pm 7.0}$ \\
 &  & 4x2 & $2.3 \pm 2.0$ & $0.0 \pm 0.0$ & $0.0 \pm 0.0$ & $0.5 \pm 0.3$ & $1.9 \pm 1.9$ & $0.0 \pm 0.0$ & $\mathbf{3.1 \pm 2.1}$ & $2.1 \pm 1.8$ \\
\cmidrule(lr){2-11}
 & \multirow{3}{*}{Teleport} & 2x4 & $35.9 \pm 4.7$ & $17.3 \pm 7.4$ & $2.7 \pm 0.8$ & $3.2 \pm 1.5$ & $0.0 \pm 0.0$ & $8.4 \pm 6.7$ & $\mathbf{48.2 \pm 2.9}$ & $36.2 \pm 6.0$ \\
 &  & 2x4d & $34.9 \pm 9.7$ & $13.9 \pm 2.9$ & $10.8 \pm 0.6$ & $3.5 \pm 0.3$ & $0.0 \pm 0.0$ & $13.0 \pm 6.4$ & $\mathbf{48.0 \pm 3.3}$ & $34.5 \pm 8.0$ \\
 &  & 4x2 & $37.1 \pm 3.3$ & $13.4 \pm 2.7$ & $11.6 \pm 1.8$ & $3.2 \pm 0.6$ & $0.0 \pm 0.0$ & $3.4 \pm 1.9$ & $\mathbf{47.8 \pm 3.4}$ & $38.8 \pm 6.5$ \\
\bottomrule
\end{tabular}
\vspace{1pt}

\caption{Success rates (\%) on all AntMaze Navigate, Stitch, and
Explore settings after one million gradient steps. Values are mean
$\pm$ standard deviation over five seeds; bold denotes the highest
available mean in each row.}
\label{tab:antmaze_final}
\end{table*}

\begin{table*}[!t]
\centering
\small
\setlength{\tabcolsep}{1.2pt}
\begin{tabular}{@{}llcccccccccc@{}}
\toprule
Layout & Config
& IHIQL & ICRL & GCMBC & GCOMIGA & GCOMAR
& \shortstack{HIQL-\\CTDE}
& \shortstack{PGLS-\\Direct}
& PGLS
& \shortstack{Flow-PGLS-\\Direct}
& \shortstack{Flow-\\PGLS} \\
\midrule
\multicolumn{12}{c}{\textit{Navigate}}\\
\midrule
\multirow{3}{*}{Arena} & 2x4  & $39.3 \pm 1.6$ & $12.8 \pm 2.5$ & $2.7 \pm 0.3$ & $0.0 \pm 0.0$ & $0.0 \pm 0.0$ & $3.6 \pm 1.8$ & $31.8 \pm 2.3$ & $23.9 \pm 3.1$ & $40.2 \pm 1.7$ & $\mathbf{43.3 \pm 1.1}$ \\
& 2x4d & $40.9 \pm 6.4$ & $12.7 \pm 2.4$ & $2.1 \pm 1.0$ & $0.0 \pm 0.0$ & $0.0 \pm 0.0$ & $5.4 \pm 1.2$ & $32.9 \pm 2.9$ & $24.9 \pm 2.8$ & $40.6 \pm 4.5$ & $\mathbf{44.2 \pm 2.3}$ \\
& 4x2  & $14.3 \pm 1.6$ & $2.8 \pm 1.0$ & $0.6 \pm 0.2$ & $0.0 \pm 0.0$ & $0.0 \pm 0.0$ & $1.8 \pm 1.0$ & $9.4 \pm 1.9$ & $8.6 \pm 2.6$ & $\mathbf{19.7 \pm 1.8}$ & $18.6 \pm 3.8$ \\
\cmidrule(lr){1-12}
\multirow{3}{*}{Medium} & 2x4  & $6.2 \pm 0.9$ & $0.6 \pm 0.4$ & $2.7 \pm 1.0$ & $0.0 \pm 0.0$ & $0.0 \pm 0.0$ & $0.8 \pm 0.4$ & $7.9 \pm 2.4$ & $8.2 \pm 1.8$ & $\mathbf{10.1 \pm 0.6}$ & $8.8 \pm 1.0$ \\
& 2x4d & $6.4 \pm 0.6$ & $1.6 \pm 0.6$ & $3.2 \pm 1.2$ & $0.0 \pm 0.0$ & $0.0 \pm 0.0$ & $0.8 \pm 0.6$ & $8.8 \pm 1.4$ & $5.6 \pm 1.2$ & $\mathbf{10.8 \pm 1.7}$ & $9.6 \pm 1.5$ \\
& 4x2  & $2.8 \pm 1.5$ & $0.2 \pm 0.2$ & $0.9 \pm 0.8$ & $0.0 \pm 0.0$ & $0.0 \pm 0.0$ & $0.7 \pm 0.5$ & $6.2 \pm 1.5$ & $3.1 \pm 1.3$ & $\mathbf{9.0 \pm 0.9}$ & $5.5 \pm 1.7$ \\
\midrule
\multicolumn{12}{c}{\textit{Stitch}}\\
\midrule
\multirow{3}{*}{Arena} & 2x4  & $7.5 \pm 1.1$ & $0.2 \pm 0.2$ & $13.8 \pm 1.4$ & $0.0 \pm 0.0$ & $0.0 \pm 0.0$ & $0.2 \pm 0.2$ & $11.0 \pm 3.4$ & $8.9 \pm 2.1$ & $11.9 \pm 0.7$ & $\mathbf{15.0 \pm 4.4}$ \\
& 2x4d & $6.1 \pm 3.0$ & $0.2 \pm 0.2$ & $14.0 \pm 1.7$ & $0.0 \pm 0.0$ & $0.0 \pm 0.0$ & $0.3 \pm 0.3$ & $10.2 \pm 1.9$ & $7.9 \pm 1.4$ & $17.9 \pm 3.9$ & $\mathbf{18.8 \pm 1.9}$ \\
& 4x2  & $1.6 \pm 0.9$ & $0.1 \pm 0.2$ & $\mathbf{9.7 \pm 1.9}$ & $0.0 \pm 0.0$ & $0.0 \pm 0.0$ & $0.0 \pm 0.0$ & $1.3 \pm 0.8$ & $2.8 \pm 0.6$ & $4.6 \pm 0.7$ & $4.9 \pm 1.8$ \\
\cmidrule(lr){1-12}
\multirow{3}{*}{Medium} & 2x4  & $2.0 \pm 0.8$ & $0.0 \pm 0.0$ & $1.8 \pm 0.5$ & $0.0 \pm 0.0$ & $0.0 \pm 0.0$ & $0.2 \pm 0.2$ & $5.0 \pm 1.9$ & $2.7 \pm 0.5$ & $5.2 \pm 0.5$ & $\mathbf{5.3 \pm 1.4}$ \\
& 2x4d & $3.0 \pm 0.8$ & $0.0 \pm 0.0$ & $3.4 \pm 0.9$ & $0.0 \pm 0.0$ & $0.0 \pm 0.0$ & $0.0 \pm 0.0$ & $5.2 \pm 1.6$ & $2.6 \pm 0.2$ & $\mathbf{6.6 \pm 1.6}$ & $5.2 \pm 1.6$ \\
& 4x2  & $1.0 \pm 0.4$ & $0.0 \pm 0.0$ & $1.6 \pm 0.8$ & $0.0 \pm 0.0$ & $0.0 \pm 0.0$ & $0.0 \pm 0.0$ & $1.0 \pm 1.4$ & $1.3 \pm 0.3$ & $\mathbf{3.0 \pm 1.4}$ & $2.7 \pm 1.0$ \\
\bottomrule
\end{tabular}
\caption{Success rates (\%) on all AntSoccer Navigate and Stitch
settings after one million gradient steps. Values are mean $\pm$
standard deviation over five seeds; bold denotes the highest
available mean in each row.}
\label{tab:complete_antsoccer_results}
\label{tab:complete_antsoccer_navigate_results}
\label{tab:complete_antsoccer_stitch_results}
\end{table*}

\section{Proof of Expected-Gradient Preservation and Action-Residual Filtering}
\label{app:pgls-reference-optimization}

Fix an agent $i$ and a common parameter state. Write
$X_i=(o_i^t,o_i^{t+k})$ for the full local hindsight context
and $w=\bar w_t^\ell$ for the team-aware weight.
All expectations below use the unweighted offline transition
law $\mathcal D$ of the main theorem. We hold the centralized
evaluator fixed throughout the comparison. The weight can
still vary across transitions with the same $X_i$ because
the evaluator uses joint observations.

\paragraph{Ideal weighted reference.}
For the shared fixed covariance $\Sigma\succ 0$, write
$\|v\|_{\Sigma^{-1}}^2=v^\top\Sigma^{-1}v$.
Given $X_i$, the weighted Gaussian reference loss in
Eq.~\eqref{eq:app-reference-loss} depends on a candidate
mean $b$ through
\[
Q_i(b\mid X_i)=\tfrac12\mathbb E_{\mathcal D}
  [w\|a_i^t-b\|_{\Sigma^{-1}}^2\mid X_i].
\]
Its gradient with respect to $b$ is
\[
\Sigma^{-1}\bigl(
 b\,\mathbb E_{\mathcal D}[w\mid X_i]
 -\mathbb E_{\mathcal D}[w a_i^t\mid X_i]\bigr).
\]
Since $w>0$, this quadratic is strictly convex. Setting the
gradient to zero gives the ideal reference mean
\begin{equation}
\mathbf m_i^w(X_i)
=\frac{\mathbb E_{\mathcal D}[w a_i^t\mid X_i]}
      {\mathbb E_{\mathcal D}[w\mid X_i]}.
\label{eq:app-weighted-reference-mean}
\end{equation}
Under the ideal-reference assumption,
$\mu_i^{\mathrm{ref}}(X_i)=\mathbf m_i^w(X_i)$.
Define the action residual $\mathbf r_i=a_i^t-\mathbf m_i^w(X_i)$.
Conditioning on $X_i$ fixes the reference mean, so substituting
Eq.~\eqref{eq:app-weighted-reference-mean} gives
\begin{align}
&\mathbb E_{\mathcal D}[w\mathbf r_i\mid X_i]\nonumber\\
&=\mathbb E_{\mathcal D}[w a_i^t\mid X_i]
-\mathbf m_i^w(X_i)\mathbb E_{\mathcal D}[w\mid X_i]\nonumber\\
&=\mathbb E_{\mathcal D}[w a_i^t\mid X_i]
-\frac{\mathbb E_{\mathcal D}[w a_i^t\mid X_i]}
      {\mathbb E_{\mathcal D}[w\mid X_i]}
 \mathbb E_{\mathcal D}[w\mid X_i]
=\mathbf 0.
\label{eq:app-weighted-orthogonality}
\end{align}
Keeping $w$ inside the conditional expectation allows the
weight and action to be correlated given $X_i$.

\paragraph{Weighted risk decomposition.}
Let $\boldsymbol\mu_i=\mu_i^\ell(o_i^t,z_i^{t+k})$, where
$z_i^{t+k}=\phi_i^{\mathrm{loc}}(o_i^t,o_i^{t+k})$.
Define $\mathbf d_i=\mathbf m_i^w(X_i)-\boldsymbol\mu_i$.
Adding and subtracting the ideal reference mean splits the
direct prediction error into two terms,
\[
a_i^t-\boldsymbol\mu_i
=\underbrace{a_i^t-\mathbf m_i^w(X_i)}_{\mathbf r_i}
+\underbrace{\mathbf m_i^w(X_i)-\boldsymbol\mu_i}_{\mathbf d_i}.
\]
Expanding the weighted squared error on a single transition gives
\begin{align}
&\tfrac{w}{2}\|a_i^t-\boldsymbol\mu_i\|_{\Sigma^{-1}}^2
\nonumber\\
&\quad=\tfrac{w}{2}\|\mathbf r_i\|_{\Sigma^{-1}}^2
+w\mathbf r_i^\top\Sigma^{-1}\mathbf d_i
+\tfrac{w}{2}\|\mathbf d_i\|_{\Sigma^{-1}}^2.
\label{eq:app-single-transition-expansion}
\end{align}
At fixed parameters, the student and reference means are
functions of $X_i$. We can therefore take $\mathbf d_i$ outside
the inner conditional expectation and apply the weighted
orthogonality identity in Eq.~\eqref{eq:app-weighted-orthogonality}.
\begin{align*}
&\mathbb E_{\mathcal D}[w\mathbf r_i^\top\Sigma^{-1}\mathbf d_i]\\
&\quad=\mathbb E_{\mathcal D}\!\left[
\mathbb E_{\mathcal D}[w\mathbf r_i^\top\Sigma^{-1}\mathbf d_i\mid X_i]
\right]\\
&\quad=\mathbb E_{\mathcal D}\!\left[
\mathbb E_{\mathcal D}[w\mathbf r_i\mid X_i]^\top
\Sigma^{-1}\mathbf d_i\right]=0.
\end{align*}
Taking expectations in Eq.~\eqref{eq:app-single-transition-expansion}
thus gives
\begin{align}
&\mathbb E_{\mathcal D}[\tfrac{w}{2}\|a_i^t-\boldsymbol\mu_i\|_{\Sigma^{-1}}^2]
\nonumber\\
&\quad=\mathbb E_{\mathcal D}[\tfrac{w}{2}\|\mathbf r_i\|_{\Sigma^{-1}}^2]
+\mathbb E_{\mathcal D}[\tfrac{w}{2}\|\mathbf d_i\|_{\Sigma^{-1}}^2].
\label{eq:app-weighted-risk-decomposition}
\end{align}
The first term is independent of the local encoder. The second
is the ideal KL guidance loss. On a single transition,
however, the cross term can contribute to the encoder gradient.
We now identify that contribution.

\begin{proof}
Write $\theta_i=\theta_{\phi_i^{\mathrm{loc}}}$ for the local-encoder
parameters and $\mathbf J_i=\partial\boldsymbol\mu_i/\partial\theta_i^\top$.
For any target $b$ held fixed during differentiation, the chain
rule gives
\[
\nabla_{\theta_i}\!\left(\tfrac{w}{2}
\|\boldsymbol\mu_i-b\|_{\Sigma^{-1}}^2\right)
=w\mathbf J_i^\top\Sigma^{-1}(\boldsymbol\mu_i-b).
\]
The Gaussian negative log-likelihood uses $b=a_i^t$ and adds
a constant independent of $\theta_i$. The KL divergence uses
the stopped reference mean $b=\mathbf m_i^w(X_i)$. Hence
\begin{align}
\widehat{\mathbf g}_i^{\mathrm{dir}}
&=w\mathbf J_i^\top\Sigma^{-1}(\boldsymbol\mu_i-a_i^t),
\label{eq:app-direct-gradient}\\
\widehat{\mathbf g}_i^{\mathrm{ref}}
&=w\mathbf J_i^\top\Sigma^{-1}
(\boldsymbol\mu_i-\mathbf m_i^w(X_i)).
\label{eq:app-reference-gradient}
\end{align}
For $\Sigma=I$, the second expression uses half the gradient
of the implemented mean-matching loss in
Eq.~\eqref{eq:app-policy-guidance-loss}, as in the main text.
Subtracting the two gradients cancels the student mean,
\begin{align}
\widehat{\mathbf g}_i^{\mathrm{res}}
&=\widehat{\mathbf g}_i^{\mathrm{dir}}
-\widehat{\mathbf g}_i^{\mathrm{ref}}\nonumber\\
&=w\mathbf J_i^\top\Sigma^{-1}
  \bigl(\mathbf m_i^w(X_i)-a_i^t\bigr)\nonumber\\
&=-w\mathbf J_i^\top\Sigma^{-1}\mathbf r_i.
\label{eq:app-action-residual-gradient}
\end{align}
This residual is precisely the gradient of the cross term in
Eq.~\eqref{eq:app-single-transition-expansion}. Indeed,
$\mathbf r_i$ is fixed and
$\partial\mathbf d_i/\partial\theta_i^\top=-\mathbf J_i$, so
\[
\nabla_{\theta_i}(w\mathbf r_i^\top\Sigma^{-1}\mathbf d_i)
=-w\mathbf J_i^\top\Sigma^{-1}\mathbf r_i.
\]
At the common parameter state, conditioning on $X_i$ fixes
$\mathbf J_i$. Hence Eq.~\eqref{eq:app-weighted-orthogonality}
gives
\begin{align*}
\mathbb E_{\mathcal D}[\widehat{\mathbf g}_i^{\mathrm{res}}\mid X_i]
&=-\mathbf J_i^\top\Sigma^{-1}
\mathbb E_{\mathcal D}[w\mathbf r_i\mid X_i]\\
&=\mathbf 0.
\end{align*}
By the tower property,
\[
\mathbb E_{\mathcal D}[\widehat{\mathbf g}_i^{\mathrm{res}}]
=\mathbb E_{\mathcal D}\!\left[
\mathbb E_{\mathcal D}[\widehat{\mathbf g}_i^{\mathrm{res}}\mid X_i]
\right]=\mathbf 0.
\]
Taking expectations in the single-transition decomposition
$\widehat{\mathbf g}_i^{\mathrm{dir}}
=\widehat{\mathbf g}_i^{\mathrm{ref}}
+\widehat{\mathbf g}_i^{\mathrm{res}}$
therefore yields
\[
\mathbb E_{\mathcal D}[\widehat{\mathbf g}_i^{\mathrm{dir}}]
=\mathbb E_{\mathcal D}[\widehat{\mathbf g}_i^{\mathrm{ref}}].
\qedhere
\]
\end{proof}

\end{document}